%% file: main.tex
\documentclass{article}

\usepackage{microtype}
\usepackage{graphicx}
\usepackage{subcaption}
\usepackage{booktabs} % for professional tables
\usepackage{float}
\usepackage{hyperref}
\usepackage{multirow}
\usepackage{xurl}
\usepackage{siunitx}

\usepackage[preprint]{icml2027}

\usepackage{amsmath}
\usepackage{amssymb}
\usepackage{mathtools}
\usepackage{amsthm}

\usepackage[capitalize,noabbrev]{cleveref}

\theoremstyle{plain}
\newtheorem{theorem}{Theorem}[section]

\theoremstyle{definition}

\theoremstyle{remark}
\newtheorem{remark}[theorem]{Remark}

\usepackage[textsize=tiny]{todonotes}

\icmltitlerunning{PRQ: Vector Quantization with Pseudo-Random Implicit Codebooks}

\begin{document}

\twocolumn[
  \icmltitle{PRQ: Vector Quantization with Pseudo-Random Implicit Codebooks}

  % the [accepted] option to the icml2027 package.


  \icmlsetsymbol{equal}{*}

  \begin{icmlauthorlist}
    \icmlauthor{Marina Neseem}{comp}
    \icmlauthor{Ganesh Ajjanagadde}{comp}
    \icmlauthor{Sweta Priyadarshi}{comp}
    \icmlauthor{Vikram Suresh}{comp}
    \icmlauthor{Rangharajan Venkatesan}{comp}
    \icmlauthor{Ben Keller}{comp}
    \icmlauthor{Aniket Shivam}{comp}
    \icmlauthor{Pradeep Ramani}{comp}
    \icmlauthor{Andrii Skliar}{comp}
    \icmlauthor{Luke Alonso}{comp}
    \icmlauthor{Tijmen Blankevoort}{comp}
    \icmlauthor{Brucek Khailany}{comp}
  \end{icmlauthorlist}

  \icmlaffiliation{comp}{Nvidia}

  \icmlcorrespondingauthor{Marina Neseem}{mneseem@nvidia.com}

  \icmlkeywords{Machine Learning, ICML}

  \vskip 0.3in
]



\printAffiliationsAndNotice{}  % no special notice (required even if empty)

\begin{abstract}
Large language models are often bottlenecked by memory bandwidth and storage, motivating ultra-low-bit parameter compression. Existing vector quantization (VQ) methods rely on explicit codebooks or complex structured decoding, making high-dimensional VQ costly. We show that increasing vector dimension consistently improves reconstruction quality and prove that random codebooks in $2d$ dimensions outperform any structured codebook in $d$ dimensions at the same bitrate.
We introduce PRQ which represents vectors as compact pseudo-random seeds and decodes them directly into FP4 values through lightweight deterministic generation. PRQ enables large, implicit high-dimensional codebooks without codebook storage, with efficient on-the-fly decoding for FP4 tensor-core inference.
Across the Qwen3.8, Gemma-4, DeepSeek-V4, and Nemotron-3.5 families, PRQ achieves competitive accuracy with prior VQ methods on reasoning and agentic benchmarks. With finetuning, 16-dimensional PRQ achieves Pareto-optimal accuracy–compression trade-offs at 1 bit per parameter, extending beyond the commonly assumed 2-bit limit. On DGX Spark, PRQ achieves up to \(3.7\times\) GEMM speedup and up to 38\% higher end-to-end generation throughput over NVFP4.
\end{abstract}

\section{Introduction}
\input{intro}

\section{Random Vector Quantization}
\label{sec:method}
\input{methodology}

\section{Related Work}
\input{related_work}

\section{LLM Quantization Accuracy Results}
\label{sec:evaluation}
\input{evaluation}

\section{Kernel Design and Performance}
\label{sec:kernels}
\input{kernels}

\section{Conclusion}

We introduced PRQ, a vector quantization format with no stored codebook: weights are short seeds
that a linear congruential generator expands into FP4 values inside the matrix multiply. PRQ
matches stored-codebook methods at 3 bits per weight and stays within about one point of the explicit calibrated codebook at 2 bits, and with quantization-aware distillation it reaches the Pareto front at 1 bit.
On DGX Spark, our kernels are up to 3.7$\times$ faster than NVFP4 and improve end-to-end
throughput by up to 38\%. An implicit pseudo-random codebook is thus sufficient for accurate
low-bit LLM weights, and removing the codebook is what makes them fast.

\clearpage
\section*{Acknowledgements}
We thank Rasoul Shafipour and Charbel Sakr for the discussions. We also thank Asma Kuriparambil Thekkumpate, Suguna Varshini Velury, and Kinjal Patel for their help with evaluations and implementations.

\bibliography{main}
\bibliographystyle{icml2027}

%%%%%%%%%%%%%%%%%%%%%%%%%%%%%%%%%%%%%%%%%%%%%%%%%%%%%%%%%%%%%%%%%%%%%%%%%%%%%%%
%%%%%%%%%%%%%%%%%%%%%%%%%%%%%%%%%%%%%%%%%%%%%%%%%%%%%%%%%%%%%%%%%%%%%%%%%%%%%%%
% APPENDIX
%%%%%%%%%%%%%%%%%%%%%%%%%%%%%%%%%%%%%%%%%%%%%%%%%%%%%%%%%%%%%%%%%%%%%%%%%%%%%%%
%%%%%%%%%%%%%%%%%%%%%%%%%%%%%%%%%%%%%%%%%%%%%%%%%%%%%%%%%%%%%%%%%%%%%%%%%%%%%%%
\newpage
\appendix
\onecolumn
\input{appendix}
%%%%%%%%%%%%%%%%%%%%%%%%%%%%%%%%%%%%%%%%%%%%%%%%%%%%%%%%%%%%%%%%%%%%%%%%%%%%%%%
%%%%%%%%%%%%%%%%%%%%%%%%%%%%%%%%%%%%%%%%%%%%%%%%%%%%%%%%%%%%%%%%%%%%%%%%%%%%%%%

\end{document}

%% file: intro.tex
Compressing large language models (LLMs) is essential for efficient deployment as model scale continues to grow~\cite{hoffmann2022training}. This challenge is particularly pronounced in Mixture-of-Experts (MoE) architectures, which significantly increase total parameter count while activating only a subset per token~\cite{shazeer2017moe,liu2024deepseek}. During autoregressive decoding, moving model weights can limit performance, making parameter compression valuable for reducing both memory requirements and inference latency~\cite{yuan2024llmroofline}.

Vector quantization (VQ) offers an attractive rate--distortion trade-off below 4 bits per weight by jointly encoding multiple weights: a \(d\)-dimensional vector represented by a \(b\)-bit index requires \(b/d\) bits per weight. Increasing vector dimension can improve reconstruction quality, but makes efficient decoding more challenging. Explicit codebooks incur storage and lookup overheads~\cite{van2024gptvq,alistarh2024linearityquant}, while structured and additive codebooks introduce reconstruction costs~\cite{aqlm,tseng2024qtip,tseng2024quip,savkin2025nestquant,yang2026sealkv}. These costs can erode the inference gains from compression.

Random codebooks offer a promising route to high-dimensional VQ. Classical rate--distortion theory establishes their asymptotic optimality~\cite{shannon1959coding}. We  show that, for an isotropic Gaussian source in the high-rate limit, random codebooks in \(2d\) dimensions achieve lower expected distortion than any \(d\)-dimensional quantizer at the same bits per element, for \(d \geq 4\). Exploiting this advantage requires efficient decoding from large, high-dimensional codebooks.

\begin{figure*}
    \centering
    \includegraphics[width=0.95\linewidth]{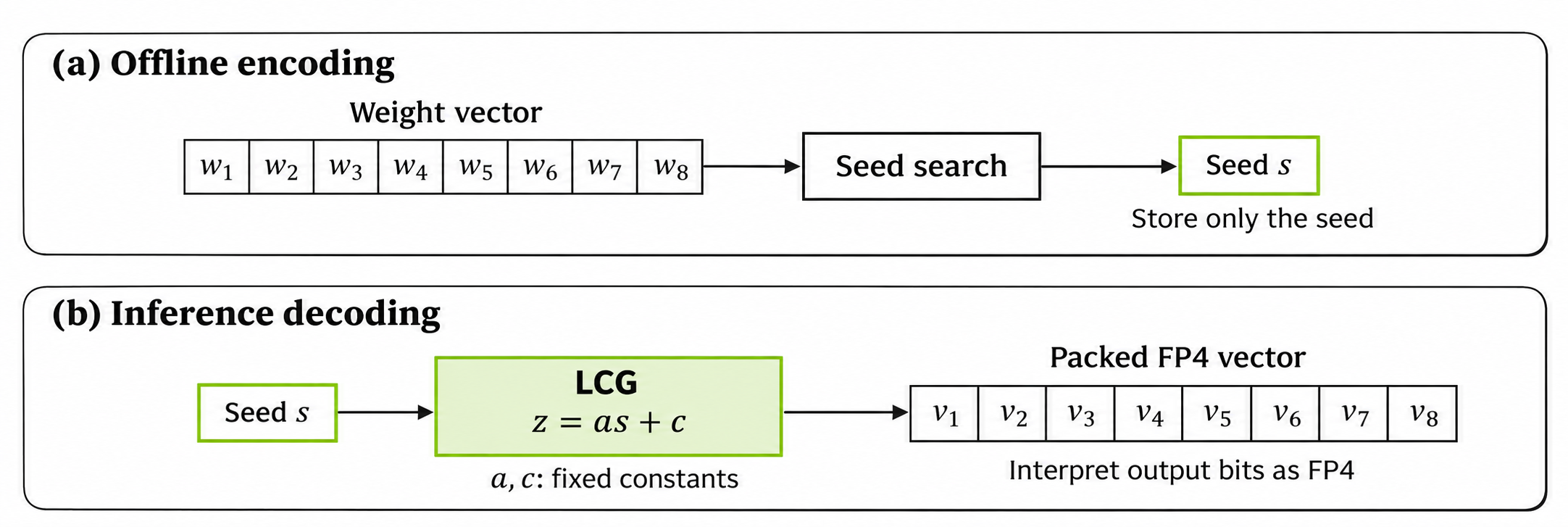}
    \caption{PRQ encoding and decoding pipeline. (a) Encoding, PRQ partitions the input tensor into vectors and selects a seed whose PRNG-generated values approximate each vector, storing only the seed. (b) Decoding, an LCG computes $z = (a s + c) \bmod 2^w$, where $s$ is the stored seed and $a$ and $c$ are fixed constants. The output is interpreted directly as $w/4$ packed FP4 values.}
    \label{fig:PRQ_compression}
\vspace{-15pt}
\end{figure*}

We introduce PRQ, a VQ method that represents each vector as a compact pseudo-random seed and reconstructs it through lightweight deterministic generation (Figure~\ref{fig:PRQ_compression}). During encoding, PRQ searches for a seed whose generated vector closely approximates the input. During decoding, a linear congruential generator (LCG)~\cite{numericalrecipes2007,knuth2014taocpseminumerical} maps the seed to a packed vector of FP4 values, enabling efficient FP4 tensor-core inference. PRQ thus supports large implicit codebooks without codebook storage or lookups.

Our contributions are as follows:
\vspace{-10pt}
\begin{itemize}
\item We introduce PRQ, a vector quantization method that represents vectors as compact seeds into implicit PRNG-generated codebooks. Its LCG-based decoder generates a packed FP4 vector using at most two integer multiply-add operations (Section~\ref{sec:method}).
\item We establish theoretical foundations for codebook design. Rate-distortion analysis identifies E2M1 (FP4) as the optimal 4-bit element format among those analyzed (Section~\ref{sec:finite_alphabet}). For isotropic Gaussian sources in the high-rate limit, our dimension-doubling theorem shows that random codebooks in $2d$ dimensions outperform any $d$-dimensional quantizer at the same bits per element for $d \geq 4$ (Theorem~\ref{thm:doubling}).
\item We demonstrate that PRQ achieves competitive accuracy with prior 2-bit and 3-bit compression methods across multiple LLMs and benchmarks. With fine-tuning, we further show that 1-bit-per-weight compression can lie on the accuracy--compression Pareto frontier, extending the practical operating range beyond 2 bits per weight (Section~\ref{sec:evaluation}).
\item We develop fused GPU kernels for 1-, 2- and 3-bit PRQ on the NVIDIA DGX Spark supporting both FP4 and BF16 activations, which run
up to 3.7$\times$ faster than NVFP4 at the kernel level and deliver up to 38\% higher end-to-end throughput (Section~\ref{sec:kernels}).
\end{itemize}

% \begin{figure*}[t]
%     \centering
%     \begin{subfigure}{0.49\textwidth}
%         \centering
%         \includegraphics[width=\linewidth]{figs/clean_vq_plot_1b.pdf}
%         \caption{1-bit DeepSeek-R1 - MMLU Accuracy.}
%     \end{subfigure}
%     \hfill
%     \begin{subfigure}{0.49\textwidth}
%         \centering
%         \includegraphics[width=\linewidth]{figs/clean_vq_plot_2b.pdf}
%         \caption{2-bit DeepSeek-R1 - MMLU Accuracy.}
%     \end{subfigure}
%     \caption{Vector quantization accuracy improves with dimension. Calibrated (Lloyd--Max) and structured (E8, D4) codebooks perform best at low dimensions, but their advantage diminishes as dimension grows. At higher dimensions, random codebooks become competitive with structured lattices; for example, at 2 bits, an 8D random codebook outperforms the 4D D4 baseline.}
%     \label{fig:vector_dim_vs_accuracy}
% \end{figure*}
% \vspace{-20pt}
\begin{figure*}[t]
    \centering
    \begin{subfigure}{0.49\textwidth}
        \centering
        \includegraphics[width=\linewidth]{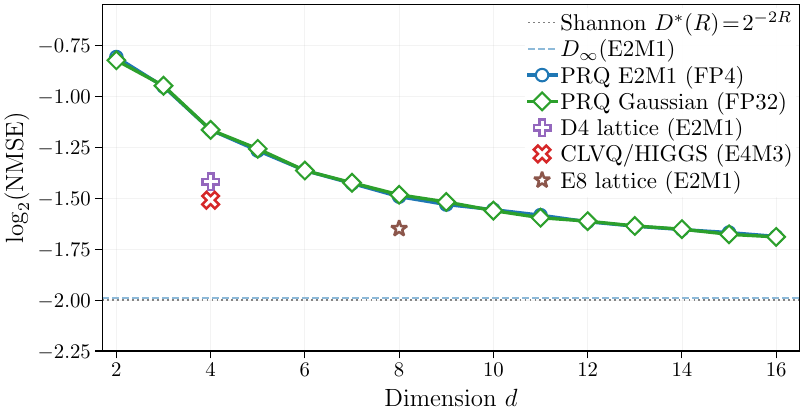}
        \caption{$R = 1$ bit/element, $d = 2$ to $16$.}
        \label{fig:gaussian_sol_r1}
    \end{subfigure}
    \hfill
    \begin{subfigure}{0.49\textwidth}
        \centering
        \includegraphics[width=\linewidth]{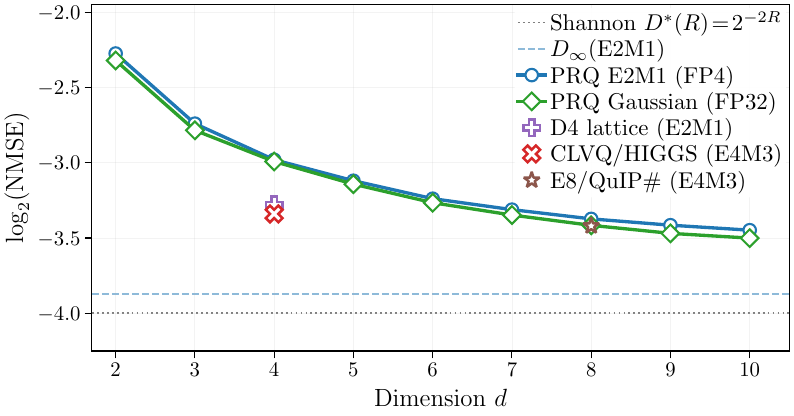}
        \caption{$R = 2$ bits/element, $d = 2$ to $10$.}
        \label{fig:gaussian_sol}
    \end{subfigure}
    \caption{Gaussian rate--distortion comparison across vector dimensions. PRQ's E2M1 random codebooks closely track the Gaussian (FP32) baseline with negligible finite-alphabet penalty. While structured lattices (D4, E8) perform better at the same dimension, dimension doubling closes the gap: PRQ at $d=16$ surpasses E8 at $d=8$ for 1-bit, while PRQ at $d=8$ surpasses D4 at $d=4$ for 2-bit.}
    \label{fig:gaussian_sol_combined}
\vspace{-15pt}
\end{figure*}

% \begin{figure*}[t]
%     \centering
%     \begin{subfigure}{0.32\textwidth}
%         \centering
%         \includegraphics[width=\linewidth]{figs/ph.png}
%         \caption{VQ distortion decreases with vector dimensionality,
%         converging for random and structured codebooks.}
%     \end{subfigure}
%     \hfill
%     \begin{subfigure}{0.32\textwidth}
%         \centering
%         \includegraphics[width=\linewidth]{figs/ph.png}
%         \caption{Decoding ALU cost per weight for codebook-free VQ
%         schemes. PRQ requires a single integer multiply-add.}
%     \end{subfigure}
%     \hfill
%     \begin{subfigure}{0.32\textwidth}
%         \centering
%         \includegraphics[width=\linewidth]{figs/ph.png}
%         \caption{HBM bandwidth utilization on B200. PRQ
%         saturates achievable bandwidth at 99.3\%.}
%     \end{subfigure}
%     \caption{PRQ combines low decoding cost with near-optimal
%     memory bandwidth utilization. (a)~Random codebooks match structured
%     ones at high dimension. (b)~Decoding requires minimal ALU work.
%     (c)~Decompression saturates HBM bandwidth on Blackwell.}
%     \label{fig:three_row}
% \end{figure*}

%% file: methodology.tex
We first review vector codebooks and microscaled FP4
formats, then describe PRQ's codebook construction,
decoding, encoding, and design choices.

\subsection{Vector Codebooks}
\label{sec:vector_codebooks}

A \emph{vector codebook} $\mathcal{C} \subset \mathbb{R}^d$
contains $M=2^b$ codewords:
\[
\mathcal{C} \triangleq \{c_1, c_2, \ldots, c_M\}.
\]
Representing each $d$-dimensional vector by a $b$-bit index
corresponds to a bitrate of $R=b/d$ bits per element.

Codebooks differ in how their codewords are constructed
and represented. \emph{Random codebooks} draw codewords
independently from a distribution $q$ over
$\mathcal{A}^d$, where $\mathcal{A}$ is the element alphabet.
\emph{Algebraically structured codebooks} exploit geometric
structure, such as subsets of the D4, E8, or Leech
lattices~\cite{tseng2024quip,savkin2025nestquant,
kaplan2025nested,van2026leech}, or trellis structures~\cite{marcellin1990trellis,tseng2024qtip}.
\emph{Data-calibrated codebooks} adapt their codewords to
the input distribution~\cite{aqlm,alistarh2024linearityquant,
park2025codegemm}.

The codebook representation determines the cost of
reconstructing a vector from its index. Explicit
representations require codeword storage and lookups,
while implicit representations reconstruct codewords
through computation. PRQ uses compact seeds as indices
into an implicit pseudo-random codebook, generating
FP4 codewords directly during decoding.

\subsection{Microscaled FP4 Formats}
\label{microscaled_formats}

Microscaled FP4 formats, including MXFP4 and
NVFP4~\cite{rouhani2023microscalingdataformats,nvfp4},
combine 4-bit values with a shared higher-precision scale
for each block of elements. NVFP4, for example, uses
E2M1 values with a shared E4M3 microscale per 16-element
block. We distinguish the \emph{block size}, which
determines scale sharing, from the \emph{vector dimension},
which determines how many elements are jointly encoded.
In PRQ, each block contains one or more vectors, allowing
randomness-based compression within the microscaled FP4
representation.

\subsection{PRQ Codebook Construction}
\label{sec:codebook_construction}

PRQ represents codewords implicitly through pseudo-random
generation. Let $\mathcal{S}$ denote the seed space, such as
$\mathcal{S}=\{0,1,\ldots,2^{16}-1\}$ for 16-bit seeds.
A deterministic PRNG maps each seed $s \in \mathcal{S}$
to a $4d$-bit output, which is partitioned into 4-bit groups
and interpreted as E2M1 values:
\[
c_s = \phi(\mathrm{PRNG}(s)) \in \mathbb{R}^d,
\]
where $\phi$ denotes the fixed bit-to-FP4 mapping.

The resulting codebook
$\mathcal{C}=\{c_s:s\in\mathcal{S}\}$
requires no explicit storage during inference, since each
codeword is reconstructed from its seed.
For a $b$-bit seed, the nominal bitrate is $R=b/d$
bits per element, excluding scales.
For example, expanding a 16-bit seed into a 32-bit LCG
output produces eight FP4 values at 2 bits per element.

\paragraph{Why random codebooks suffice.}
Classical rate-distortion theory establishes that
appropriately distributed random codebooks asymptotically
achieve the normalized Gaussian rate--distortion limit
$D(R)=2^{-2R}$ as dimension
increases~\cite{shannon1959coding}.
Our dimension-doubling theorem
(Theorem~\ref{thm:doubling}) further shows that, for an
isotropic Gaussian source in the high-rate limit and
$d \geq 4$, random codebooks in $2d$ dimensions achieve
lower expected distortion than any $d$-dimensional
quantizer at the same bits per element.

These results motivate increasing vector dimension,
which we evaluate empirically for PRQ's deterministic
pseudo-random FP4 codebooks.
Figure~\ref{fig:gaussian_sol_combined} illustrates this
dimensionality benefit: PRQ's E2M1 codebooks closely
track the Gaussian codebook baseline at $R=1$ and $R=2$,
with a small finite-alphabet penalty
(Appendix~\ref{sec:finite_alphabet}).

\subsection{PRQ Decoding}
\label{sec:decoding}

At inference time, PRQ reconstructs each vector from its
stored seed $s$ using 32-bit integer multiply-add (IMAD)
operations:
\[
z_j = (a_j s + \beta_j) \bmod 2^{32},
\]
where $(a_j,\beta_j)$ are fixed constant pairs, distinct
for each $j$. The outputs are concatenated or truncated
according to Table~\ref{tab:PRQ_construction} to form a
$4d$-bit sequence $\mathbf{b}$. Each 4-bit group is
interpreted directly as an E2M1 value, yielding the
codeword $c_s=\phi(\mathbf{b})$.

\begin{table}[t]
\centering
\caption{PRQ decoding configurations. Bitrates exclude
shared microscales. Each IMAD uses 32-bit arithmetic.}
\label{tab:PRQ_construction}
\small
\begin{tabular}{lcccl}
\toprule
Variant & Seed bits & IMADs & $d$ & Output bits used \\
\midrule
PRQ1 & 16 & 2 & 16 &
\shortstack[l]{Concatenate two\\32-bit outputs} \\
PRQ2 & 16 & 1 & 8 &
\shortstack[l]{Full 32-bit\\output} \\
PRQ3 & 12 & 1 & 4 &
\shortstack[l]{Least significant\\16 bits} \\
\bottomrule
\end{tabular}
\vspace{-10pt}
\end{table}

Together with the shared microscale $\alpha_B$ of the
containing block $B$, the codeword represents the
reconstructed weights $\hat{w}=\alpha_B c_s$.
The packed FP4 values and microscale are consumed
directly by tensor cores~\cite{nvtensorcore}, after microscale broadcast in registers to match HW matrix multiplication (MMA) instruction expectations.
Seed expansion and FP4 reinterpretation operate entirely
in registers, requiring no codebook reads from global memory.

\subsection{PRQ Encoding}
\label{sec:encoding}

For each block $B$, the encoder first computes a shared
microscale $\alpha_B$. We use max-based scaling for
post-training quantization (PTQ), based on the block's
maximum absolute value, and RMS-based scaling for
quantization-aware distillation (QAD), based on its
root-mean-square value.
Each vector $w \in \mathbb{R}^d$ within the block is
normalized as $\tilde{w}=w/\alpha_B$ and encoded by
selecting the nearest codeword:
\[
s^* = \arg\min_{s \in \mathcal{S}}
\|\tilde{w}-c_s\|_2^2.
\]
The compressed representation stores one seed per vector
and one microscale per block.

\paragraph{Hierarchical search.}
For offline PTQ, exhaustive search over $\mathcal{S}$
is practical as a one-time cost.
When encoding speed matters, such as during QAD or
online quantization, PRQ accelerates search using an
inverted-file (IVF) index~\cite{knuth1998taocpsorting}. The codebook is materialized
once and partitioned into coarse clusters.
For each normalized input $\tilde{w}$, the encoder probes
the $T$ nearest clusters and searches their codewords
using the same nearest-neighbor objective.
With $T=4$, this reduces search cost by approximately
$15\times$ with negligible quality loss
(Appendix~\ref{sec:hierarchical_search_appendix}).

\subsection{PRQ Design Choices}
\label{sec:PRQ_design}

\paragraph{Element format: E2M1 (FP4).}
Our finite-alphabet rate--distortion analysis identifies
E2M1 as the best 4-bit element format among those analyzed
at rates $R \in \{1,2,3\}$
(Appendix~\ref{sec:finite_alphabet},
Table~\ref{tab:shortlist}).
At $R \leq 2$, the analyzed 8-bit formats provide
negligible additional benefit
(Remark~\ref{rmk:fp8_dead_zone}).
E2M1 also matches NVFP4's native element
format~\cite{nvfp4}, avoiding format conversion during
inference.

\paragraph{Effective bitrate.}
For a $b$-bit seed representing $d$ elements and a
$b_\alpha$-bit microscale shared across a block $B$,
the effective bitrate is
\[
R_{\mathrm{eff}} = \frac{b}{d} + \frac{b_\alpha}{|B|}.
\]
Increasing $d$ at fixed seed width reduces the seed
cost per weight, while the scale overhead remains
unchanged for a given microscaling configuration.

\paragraph{PRNG family.}
Across the PRNG families evaluated in
Appendix~\ref{sec:prng_insensitivity}, we observe
negligible differences in quantization accuracy.
We therefore select an LCG for its low decoding cost.
For example, PRQ2b uses
\[
z = (1664525\,s + 1013904223) \bmod 2^{32},
\]
which maps to a single 32-bit integer multiply-add
on the GPU (Section~\ref{sec:kernels}).

%% file: related_work.tex
\textbf{LLM compression and quantization.}
Post-training quantization (PTQ) compresses pretrained LLMs without retraining, making it the dominant deployment approach. AWQ~\cite{lin2024awq} uses activation-aware scaling, OmniQuant~\cite{shao2023omniquant} learns quantization transformations and clipping parameters, and GPTQ~\cite{frantar2022gptq} performs Hessian-aware low-bit quantization. LO-BCQ~\cite{elangovan2025bcq} reduces reconstruction error by assigning tensor blocks to locally optimized quantizers. While these methods perform well at 4 bits, accuracy degrades sharply at 2--3 bits because scalar quantization cannot exploit the joint structure of weight vectors. WaterSIC~\cite{lifar2026watersic} takes an information-theoretic approach and achieves near-optimal distortion, but requires runtime entropy decoding.

\textbf{Vector Quantization.}
Vector quantization jointly encodes parameter blocks, providing better rate-distortion trade-offs than scalar quantization at the cost of exponentially growing codebooks. AQLM~\cite{aqlm} and GPTVQ~\cite{van2024gptvq} learn explicit codebooks but incur storage and lookup overheads at inference. More recent methods replace explicit codebooks with structured representable sets, including E8 lattices~\cite{tseng2024quip,savkin2025nestquant}, hierarchical D4 lattices~\cite{kaplan2025nested}, the Leech lattice~\cite{van2026leech}, and trellis codes~\cite{tseng2024qtip,yang2026sealkv}, reducing storage costs but introducing algebraic decoding and additional structured transforms during inference. In contrast, PRQ generates codewords pseudo-randomly from short seeds at decode time, requiring at most two integer multiply-add per vector without extra storage overheads.
% The trade-off is a more expensive encoder, which
% performs nearest-neighbor search over the implicit codebook.
% We address encoder complexity with a hierarchical encoding
% scheme (Section~\ref{sec:encoding}).

\textbf{PRNGs for LLM compression.}
% SeedLM~\cite{shafipour2024seedlm} also proposed using PRNGs for weight compression by approximating each weight block as a linear combination
% of a random matrix and calibrated $int4$ coefficients ($P$), requiring a
% matrix-vector multiply at decode time.
% The $P > 0$ constraint forces a coefficient overhead of
% $4P + 4$ bits per block, leaving fewer bits for seed.
% At 3~bpw---the lowest rate SeedLM targets---SeedLM achieves
% $-4.42$ in $\log_2\,\text{NMSE}$, trailing PRQ's random
% codebook ($-4.80$) by $0.38$.
% In contrast, PRQ generates codewords directly from compact seeds at decode time, requiring only a single multiply-add per element and eliminating matrix–vector operations, yielding both higher accuracy and lower decoding cost.
SeedLM~\cite{shafipour2024seedlm} also proposed using PRNGs for weight compression by representing weight blocks as linear combinations of a PRNG-generated random matrix and calibrated low-precision coefficients, requiring a matrix-vector multiply during decoding. This design also incurs coefficient overhead that reduces the effective bit budget available for seed representation, negatively impacting accuracy.
Specifically, at 3~bpw---the lowest rate SeedLM targets---SeedLM achieves
$-4.42$ in $\log_2\,\text{NMSE}$, trailing PRQ's random codebook ($-4.80$) by $0.38$.
In contrast, PRQ generates codewords directly from compact seeds, eliminating matrix–vector operations and enabling more efficient decoding while achieving higher accuracy.

%% file: evaluation.tex
\begin{table*}[t]
\centering
\setlength{\tabcolsep}{4pt}

\caption{Post-training quantization of different formats. Each entry is the mean of five benchmarks (MMLU-Pro, GPQA Diamond, LiveCodeBench, Tau2, and SciCode). \emph{Codebook shape} is the codebook dimension each method must keep and look up at decode time (entries $\times$ dimension); PRQ regenerates its codewords from the index and stores none. Best quantized result per bit width in bold.}
\label{tab:main}
\begin{tabular}{llcccccccc}
\toprule
Bits & Method & \shortstack{Stored\\Codebook Shape}
  & \shortstack{Super\\3.5}
  & \shortstack{Lightning\\3.5}
  & \shortstack{Gemma 4\\26B}
  & \shortstack{Qwen\\Flash-Next}
  & \shortstack{Qwen\\27B}
  & \shortstack{DeepSeek\\V4 Flash}
  & Mean \\
\midrule
16 & Baseline & -- & 77.1 & 67.7 & 69.9 & 80.6 & 78.4 & 78.7 & 75.4 \\
\midrule
4.5 & NVFP4 & none & 76.8 & 67.7 & 69.3 & 80.7 & 78.1 & 78.0 & 75.1 \\
\midrule
3.06 & HIGGS & $64{\times}2$ & 76.5 & \textbf{66.7} & \textbf{69.5} & 80.5 & 76.8 & \textbf{78.8} & 74.8 \\
3.06 & IQ3\_XXS & $256{\times}4$ & 76.3 & 65.9 & 69.4 & 80.0 & 73.9 & 78.5 & 74.0 \\
3.06 & K-means & $4096{\times}4$ & 76.2 & 66.4 & 68.4 & \textbf{81.0} & \textbf{77.6} & 78.1 & 74.6 \\
3.06 & \textbf{PRQ-3 (ours)} & none & \textbf{76.7} & \textbf{66.7} & 69.4 & 80.1 & 77.5 & 78.2 & 74.7 \\
\midrule
2.06 & E8P & $256{\times}8$ & 74.7 & 62.8 & 64.2 & 78.1 & 65.1 & 68.9 & 69.0 \\
2.06 & HIGGS & $256{\times}4$ & 75.5 & 63.1 & 64.4 & 77.7 & 59.7 & 53.8 & 65.7 \\
2.06 & K-means & $65536{\times}8$ & 75.3 & \textbf{63.5} & 64.0 & 78.3 & \textbf{70.1} & \textbf{78.0} & 71.5 \\
2.06 & IQ2\_XXS & $256{\times}8$ & 74.4 & 58.8 & 64.8 & 75.2 & 30.8 & 55.4 & 59.9 \\
2.06 & \textbf{PRQ-2 (ours)} & none & \textbf{75.6} & 62.7 & \textbf{65.2} & \textbf{79.3} & 65.8 & 74.9 & 70.6 \\
\bottomrule
\end{tabular}
\vspace{-10pt}
\label{tab:average_llms_accuracy}
\end{table*}

\begin{table}[t]
\centering
\caption{Weights quantized in each model. Only weights are quantized;
attention, embeddings, the output head, normalization layers, routers and shared experts stay in BF16}
\label{tab:quantized-layers}
\setlength{\tabcolsep}{4pt}

\begin{tabular}{llc}
\toprule
Model & \begin{tabular}[c]{@{}c@{}} Quantized\\ Weights\end{tabular} & \begin{tabular}[c]{@{}c@{}} Quantized\\ Weights (\%)\end{tabular} \\
\midrule
Nemotron 3.5 Super   & Routed experts                  & 92.8 \\
Nemotron 3.5 Lightning    & Routed experts                  & 93.0 \\
Gemma 4 26B-A4B      & All experts                     & 88.5 \\
Qwen 3.8 Flash-Next  & Routed experts                  & 68.1 \\
DeepSeek V4 Flash    & Routed experts                  & 97.4 \\
Qwen 3.8 27B         & All MLP layers                  & 62.6 \\
\bottomrule
\end{tabular}
\label{tab:quantized_weights}
\vspace{-15pt}
\end{table}
We evaluate \textit{PRQ} on dense and mixture-of-experts LLMs spanning a range of model sizes. Our evaluation includes Qwen3.8-27B and Qwen3.8-Flash-Next~\cite{qwen3p8},
Nemotron-3.5 Lightning and Nemotron-3.5 Super~\cite{nemo3p5}, Gemma-4-26B-A4B~\cite{team2026gemma}, DeepSeek-V4 Flash~\cite{xu2026deepseekv4}, and Llama-2 7B~\cite{touvron2023llama}.

We first compare PRQ's pseudo-random codebooks with prior VQ codebooks at 2 and 3 bits per weight under post-training quantization (Section~\ref{ptq_weights}).
We then evaluate quantization-aware distillation, including compression to 1 bit per weight (Section~\ref{qat-weights}), and compare PRQ with previous work in literature on Llama-2 7B (Section~\ref{ptq_llama}).

\subsection{Post-Training Quantization Results}
\label{ptq_weights}

We evaluate PRQ under post-training quantization (PTQ)~\cite{nagel2021white}, quantizing pretrained weights without fine-tuning while leaving activations in full precision.
We compare PRQ with the CLVQ codebooks~\cite{pages2003clvq} used in HIGGS~\cite{alistarh2024linearityquant}, the E8P lattice codebook from QuIP\#~\cite{tseng2024quip}, and K-means codebooks learned from sampled LLM weight vectors.
The K-means codebooks match PRQ's vector dimension and number of entries.
These comparisons use a common scaling scheme---one max-based scale per 128 weights---to assess codebook quality rather than reproduce each method's complete quantization pipeline.
We also include IQ formats~\cite{kawrakow2024iq2, llamacpp2024iq3} with their native scaling and NVFP4 as a 4-bit baseline.
Among the compared VQ codebooks, PRQ uniquely reconstructs FP4 elements that can be consumed directly by FP4 tensor cores; the others use different element grids or, for K-means, BF16 values.
Our goal is to determine whether PRQ's pseudo-random codebooks can match structured and data-calibrated alternatives without explicit codebook storage or data-dependent codebook construction.

\begin{table*}[t]
\centering
\setlength{\tabcolsep}{6pt}
\caption{Per-benchmark results for Nemotron~3.5 Super. Mean is over the seven benchmarks to its left;
$^\ddagger$: mean over six benchmarks. $\pm$ is the standard deviation across repeat runs. Best quantized result per bit width in bold.}
\label{tab:detail-nemotron35-super-main}
\begin{tabular}{llcccccccc}
\toprule
Bits & Method & MMLU-Pro & GPQA & LCB & Tau2 & SciCode & IFBench & SWE-V & Mean \\
\midrule
16 & Baseline & 87.3{\scriptsize$\pm$0.3} & 90.2{\scriptsize$\pm$1.1} & 88.7{\scriptsize$\pm$0.8} & 71.9{\scriptsize$\pm$1.9} & 47.3{\scriptsize$\pm$2.1} & 72.8{\scriptsize$\pm$1.8} & 70.2{\scriptsize$\pm$2.0} & 75.5{\scriptsize$\pm$0.6} \\
\midrule
4.5 & NVFP4 & 87.3{\scriptsize$\pm$0.3} & 89.8{\scriptsize$\pm$1.0} & 87.9{\scriptsize$\pm$0.2} & 71.8{\scriptsize$\pm$1.1} & 47.2{\scriptsize$\pm$1.8} & 72.2{\scriptsize$\pm$1.7} & 69.8{\scriptsize$\pm$2.1} & 75.2{\scriptsize$\pm$0.5} \\
\midrule
3.06 & HIGGS & \textbf{87.5{\scriptsize\boldmath$\pm$0.3}} & 88.9{\scriptsize$\pm$2.0} & 87.5{\scriptsize$\pm$0.5} & 71.5{\scriptsize$\pm$1.5} & \textbf{46.9{\scriptsize\boldmath$\pm$0.9}} & 73.0{\scriptsize$\pm$1.1} & \textbf{70.1{\scriptsize\boldmath$\pm$2.0}} & \textbf{75.1{\scriptsize\boldmath$\pm$0.5}} \\
3.06 & IQ3\_XXS & 87.0{\scriptsize$\pm$0.3} & 89.6{\scriptsize$\pm$1.1} & 86.3{\scriptsize$\pm$1.0} & 71.9{\scriptsize$\pm$2.5} & 46.6{\scriptsize$\pm$3.1} & 72.4{\scriptsize$\pm$1.7} & 70.0{\scriptsize$\pm$2.0} & 74.8{\scriptsize$\pm$0.7} \\
3.06 & K-means & 87.0{\scriptsize$\pm$0.3} & 89.2{\scriptsize$\pm$1.2} & 87.7{\scriptsize$\pm$0.5} & \textbf{72.1{\scriptsize\boldmath$\pm$2.9}} & 45.1{\scriptsize$\pm$2.6} & \textbf{73.5{\scriptsize\boldmath$\pm$0.9}} & 68.4{\scriptsize$\pm$2.1} & 74.7{\scriptsize$\pm$0.7} \\
3.06 & \textbf{PRQ-3 (ours)} & 87.4{\scriptsize$\pm$0.3} & \textbf{89.7{\scriptsize\boldmath$\pm$1.0}} & \textbf{88.0{\scriptsize\boldmath$\pm$0.3}} & 71.9{\scriptsize$\pm$1.6} & 46.6{\scriptsize$\pm$1.7} & 71.3{\scriptsize$\pm$1.7} & 69.0{\scriptsize$\pm$2.1} & 74.8{\scriptsize$\pm$0.5} \\
\midrule
2.06 & E8P & 86.1{\scriptsize$\pm$0.3} & 86.8{\scriptsize$\pm$1.3} & 83.8{\scriptsize$\pm$0.6} & 70.7{\scriptsize$\pm$1.2} & 45.8{\scriptsize$\pm$1.9} & \textbf{73.2{\scriptsize\boldmath$\pm$1.6}} & 67.4{\scriptsize$\pm$2.1} & 73.4{\scriptsize$\pm$0.5} \\
2.06 & HIGGS & 86.2{\scriptsize$\pm$0.3} & 87.9{\scriptsize$\pm$1.3} & 84.1{\scriptsize$\pm$0.6} & \textbf{73.9{\scriptsize\boldmath$\pm$2.9}} & 45.3{\scriptsize$\pm$2.6} & 71.5{\scriptsize$\pm$1.5} & \textbf{70.0{\scriptsize\boldmath$\pm$2.0}} & \textbf{74.1{\scriptsize\boldmath$\pm$0.7}} \\
2.06 & K-means & 86.3{\scriptsize$\pm$0.3} & 88.3{\scriptsize$\pm$0.5} & 85.1{\scriptsize$\pm$0.7} & 73.6{\scriptsize$\pm$3.5} & 43.3{\scriptsize$\pm$1.6} & 72.0{\scriptsize$\pm$1.3} & 66.8{\scriptsize$\pm$2.1} & 73.6{\scriptsize$\pm$0.7} \\
2.06 & IQ2\_XXS & 86.0{\scriptsize$\pm$0.3} & 87.0{\scriptsize$\pm$1.4} & 82.2{\scriptsize$\pm$0.8} & 72.2{\scriptsize$\pm$2.0} & 44.6{\scriptsize$\pm$2.5} & 70.8{\scriptsize$\pm$1.3} & 67.8{\scriptsize$\pm$2.1} & 73.0{\scriptsize$\pm$0.6} \\
2.06 & \textbf{PRQ-2 (ours)} & \textbf{86.5{\scriptsize\boldmath$\pm$0.3}} & \textbf{89.0{\scriptsize\boldmath$\pm$1.2}} & \textbf{85.5{\scriptsize\boldmath$\pm$0.9}} & 70.3{\scriptsize$\pm$0.9} & \textbf{46.8{\scriptsize\boldmath$\pm$2.4}} & 72.1{\scriptsize$\pm$2.2} & 67.8{\scriptsize$\pm$2.1} & 74.0{\scriptsize$\pm$0.6} \\
\midrule
1.06 & E8 & 70.2{\scriptsize$\pm$0.4} & 50.3{\scriptsize$\pm$3.2} & 43.0{\scriptsize$\pm$0.8} & 45.2{\scriptsize$\pm$2.0} & 26.2{\scriptsize$\pm$2.1} & 53.0{\scriptsize$\pm$1.3} & -- & 48.0{\scriptsize$\pm$0.8}$^\ddagger$ \\
1.06 & K-means & \textbf{77.3{\scriptsize\boldmath$\pm$0.4}} & \textbf{64.0{\scriptsize\boldmath$\pm$2.7}} & \textbf{53.7{\scriptsize\boldmath$\pm$2.5}} & \textbf{55.2{\scriptsize\boldmath$\pm$2.4}} & \textbf{36.1{\scriptsize\boldmath$\pm$2.4}} & \textbf{66.1{\scriptsize\boldmath$\pm$2.0}} & -- & 58.7{\scriptsize$\pm$0.9}$^\ddagger$ \\
1.06 & \textbf{PRQ-1 (ours)} & 71.6{\scriptsize$\pm$0.4} & 48.3{\scriptsize$\pm$2.1} & 48.2{\scriptsize$\pm$0.5} & 45.4{\scriptsize$\pm$3.1} & 28.5{\scriptsize$\pm$2.7} & 57.1{\scriptsize$\pm$1.8} & -- & 49.9{\scriptsize$\pm$0.8}$^\ddagger$ \\
\bottomrule
\end{tabular}
\vspace{-15pt}
\end{table*}

Table~\ref{tab:quantized_weights} specifies the weight tensors quantized in each model.
PRQ, CLVQ, E8P, and K-means use a max-based FP8 scale per 128 weights, while IQ formats and NVFP4 retain their native scaling.
We evaluate knowledge, scientific reasoning, code generation, tool use, and scientific coding using MMLU-Pro~\cite{mmlu}, GPQA~\cite{rein2023gpqa}, LiveCodeBench~\cite{jain2024livecodebench}, Tau2~\cite{barres2025tau}, and SciCode~\cite{tian2024scicode}, respectively.
% Appendices~\ref{app:ptq_setup} and~\ref{app:evals_details} provide quantization and evaluation details. Additional microscaling results appear in Appendix Table~\ref{tab:super-bs16-weights-ptq}.

Table~\ref{tab:average_llms_accuracy} compares the formats across six models.
At 3 bits, PRQ, HIGGS, and K-means achieve similar average accuracy, all within one percentage point of the full-precision baseline.
PRQ thus matches structured and learned codebooks without explicit codebook storage.
At 2 bits, performance varies more substantially across codebooks and models.
PRQ ranks first on three of the six models and second overall, within one percentage point of a K-means calibrated codebook with the same number of entries and vector dimension.
The K-means codebook contains 65{,}536 eight-dimensional BF16 codewords, requiring 1\,MiB of storage and a lookup for each decoded vector.
PRQ instead reconstructs each codeword in registers with a single integer multiply-add, avoiding codebook storage and lookup overhead.
E8P, HIGGS, and IQ2\_XXS exhibit larger accuracy drops on Qwen3.8-27B and DeepSeek-V4 Flash.
These results show that PRQ remains competitive at 2 bits despite its inexpensive decoding and composability with the fastest available 4 bit MMA instructions.
% Section~\ref{qat-weights} evaluates accuracy recovery through quantization-aware distillation.

Table~\ref{tab:detail-nemotron35-super-main} reports results across seven benchmarks for Nemotron~3.5 Super as well as run-to-run variation noise.
At 3 bits, all formats perform similarly and remain close to full precision.
At 2 bits, PRQ leads on four benchmarks and achieves a mean score close to HIGGS.
Its lower scores on Tau2 and SWE-bench Verified are comparable to the observed run-to-run variability.
At 1 bit, the accuracy gap between codebooks becomes larger, and the accuracy significantly degrades compared to the BF16 model. Section~\ref{qat-weights} evaluates accuracy recovery through quantization-aware distillation.
Per-benchmark results for the other models, and results with microblock scaling (block size 16),
are in Appendix \ref{appendix:accuracy}.

\begin{figure}[t]
    \centering
    \includegraphics[width=\linewidth]{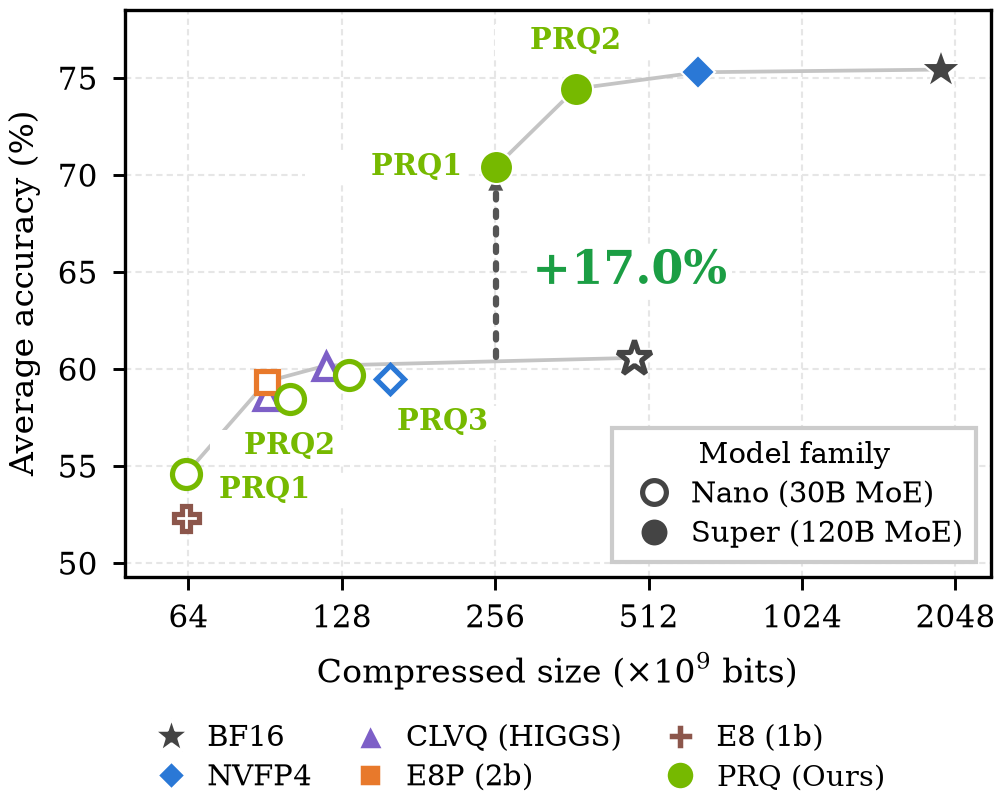}
    \caption{Quantization-aware distillation results for Nemotron-3 family of models. 1-bit PRQ Super lies on the Pareto frontier and achieves 17\% higher relative accuracy than a higher-precision Nano model at a comparable compressed size.}
    \label{fig:pareto_nemotron}
\vspace{-15pt}
\end{figure}

\begin{table*}[t]
\centering
\small
\caption{Quantization methods across benchmarks on Llama-2 7B. Entries marked with ``--'' were not reported in the corresponding papers.}
\setlength{\tabcolsep}{10pt}
\renewcommand{\arraystretch}{1}
\begin{tabular}{lccccccc}
\toprule
Method & Bits & WikiText $\downarrow$ & ARC-E $\uparrow$ & ARC-C $\uparrow$ & Winogrande $\uparrow$ & BoolQ $\uparrow$ & PiQA $\uparrow$ \\
\midrule
BF16 & 16 & 5.1101 & 73.74 & 45.05 & 69.3 & 79.39 & 78.73 \\
\midrule
AWQ & 3 & 24 & $-$ & $-$  & $-$  & $-$  &$-$   \\
OMNIQuant & 3 & 6.58 & 62.6 & 35.3 & 63.6 & $-$ & 73.6 \\
AQLM & 3 & \textbf{5.46} & 67.8 & 38.7 & $-$ & $-$ & 76.6 \\
QUIP\# NO FT & 3 & 5.6 & 53.1 & 37.7 & 67.6 & 70.6 & 76.7 \\
SeedLM & 3 & 6.6 & 69.87 & 41.21 & 66.3 & 74.28 & $-$ \\
HIGGS & 3.25 & 5.559 & $-$ & $-$  & $-$  & $-$  &$-$    \\
LO-BCQ & 3.375 & 5.79 & $-$ & $-$  & $-$  & $-$  &$-$  \\
LO-BCQ & 3.5 & 5.72 & $-$ & $-$  & $-$  & $-$  &$-$  \\
\textbf{PRQ-3 (Ours)} & \textbf{3.06} & 5.5618 & \textbf{71.17} & \textbf{43.09} & \textbf{68.19} & \textbf{75.93} & \textbf{78.35} \\
\midrule
OMNIQuant & 2 & 37.4 & 35.2 & 21.6 & 51.5 & $-$ & 57.5 \\
% AQLM & 2 & \textbf{6.93} & $-$ & $-$  & $-$  & $-$  &$-$  \\
QUIP\# (NO FT) & 2 & 8.22 & 42.8 & 32.5 & \textbf{62.4} & 62.3 & 71.2 \\
Quip (FT) & 2 & $-$ & 26 & 19.4 & 51.8 & 54.6 & $-$ \\
HIGGS & 2 & 8.637 & $-$ & $-$  & $-$  & $-$  &$-$  \\
\textbf{PRQ-2 (Ours)} & 2.0625 & \textbf{8.1813} & \textbf{55.89} & \textbf{32.85} & 56.35 & \textbf{62.63} & \textbf{71.22} \\
\midrule
LO-BCQ & 2.375 & 8.02 & $-$ & $-$  & $-$  & $-$  &$-$  \\
\textbf{PRQ-2 (Ours)} & 2.125 & \textbf{7.8042} & 57.45 & 34.64 & 60.62 & 68.1 & 73.01 \\
\textbf{PRQ-2 (Ours)} & 2.25 & \textbf{7.3681} & 60.06 & 35.49 & 63.85 & 72.17 & 73.01 \\
\bottomrule
\end{tabular}%

\label{tab:comparison_literature}
\vspace{-15pt}
\end{table*}

\subsection{Quantization-Aware Distillation Results}
\label{qat-weights}

We evaluate whether quantization-aware distillation (QAD)~\cite{xin2026quantizationawaredistillationnvfp4inference} can recover accuracy lost under PTQ and enable effective 1-bit compression.
A high-precision teacher supervises a low-bit student whose weights are quantized during the forward pass.
The training objective combines next-token prediction with a distillation loss that aligns the student's output distribution with the teacher's.
We additionally use a Jaccard-based objective to encourage overlap between their top-$k$ token sets.
Each student is trained on 10B--20B tokens.

To explore the accuracy--model-size Pareto frontier, we apply QAD to Nemotron-3 Nano, a 30B-parameter MoE with 3B active parameters~\cite{blakeman2025nemotronnano}, and Nemotron-3 Super, a 120B-parameter MoE with 12B active parameters~\cite{nvidia2026nemotron3superopen}.
We train Nano using eight formats spanning 1--4 bits per weight, and Super using PRQ1b, PRQ2b, and NVFP4.
Figure~\ref{fig:pareto_nemotron} shows the resulting trade-offs.

Among the evaluated configurations, 1-bit PRQ Super lies on the accuracy--model-size Pareto frontier.
It achieves 17\% higher relative accuracy than a higher precision Nano, demonstrating the benefit of allocating a similar memory budget to a larger model at lower precision.
This extends the observed Pareto frontier to 1 bit per weight, beyond the operating points at 2 bits and above reported by ParetoQ~\cite{liu2025paretoq} and QuIP\#~\cite{tseng2024quip}.

After QAD, vector formats at the same nominal bitrate achieve similar mean scores at 2 and 3 bits.
PRQ therefore retains competitive accuracy while avoiding explicit codebook storage and using lightweight decoding.
Per-benchmark results for the trained models appear in Appendix Table~\ref{tab:qad-nano}.

\subsection{Comparison to Literature}
\label{ptq_llama}
We evaluate PRQ on Llama-2 7B and compare with published results for prior weight compression methods.
Table~\ref{tab:comparison_literature} summarizes WikiText perplexity and downstream task accuracy.
At 3 bits per weight, PRQ achieves competitive perplexity and the highest reported accuracy on all five downstream tasks among the compared methods.
At 2 bits per weight, PRQ outperforms other VQ formats on most baselines.
Moreover, microscaling significantly improves PRQ’s perplexity and most downstream scores while modestly increasing its effective bitrate.
Overall, PRQ provides competitive compression quality without explicit codebook storage or lookup-based decoding.
Since baseline results are drawn from their respective papers and may differ in evaluation protocols and fine-tuning settings, this comparison complements the controlled codebook evaluation in Section~\ref{ptq_weights}.

%% file: kernels.tex
\begin{figure*}
    \centering
    \includegraphics[width=\linewidth]{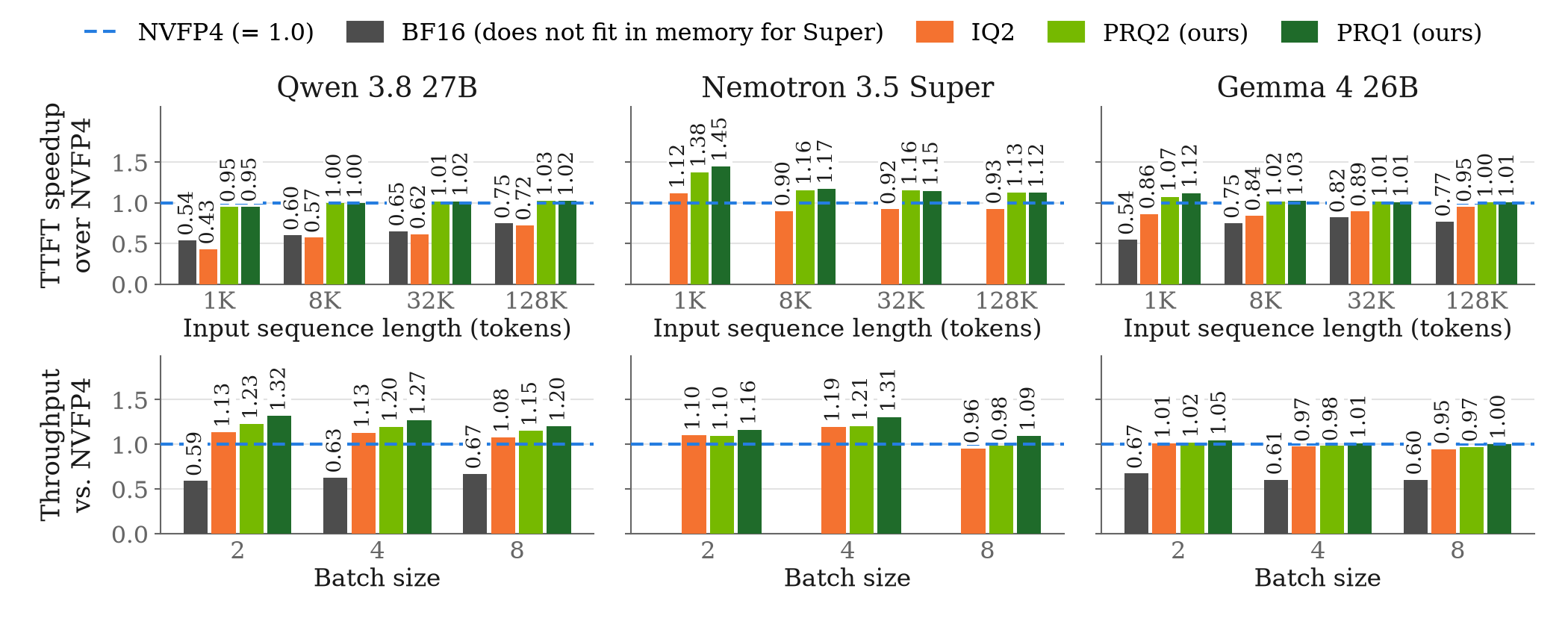}
      \setlength{\abovecaptionskip}{-15pt}
    \caption{End-to-end performance on DGX Spark, normalized to NVFP4 (dashed line); higher is better. Top: time-to-first-token speedup against input length. Bottom: generation throughput against batch size. Nemotron~3.5 Super does not fit in memory in BF16.}
    \label{fig:e2e-spark}
\vspace{-10pt}
\end{figure*}

To analyze the performance benefits of weight compression using PRQ, we implement fused matrix-multiply kernels that read PRQ seeds, decode them to vectors, and do the multiplication in a single pass. Then we profile the kernels on DGX Spark \cite{nvidia_dgx_spark}, a local-AI system whose unified memory makes weight traffic the limiting resource.

\subsection{Kernel Design}
\label{sec:kernel-design}

Our fused GEMM kernels target the SM\_120 architecture of DGX Spark and are written in CuTe
DSL~\cite{thakkar2025cutlass3}. Only the compact representation reaches shared memory: seeds, one
FP8 scale per 128 weights, and activations. Each warp expands its seeds directly into the
FP4 operand registers of the block-scaled tensor-core instruction, so there is no expanded weight
buffer and no codebook lookup.

Decoding costs one 32-bit integer multiply-add per seed: $z = (1664525\,s + 1013904223) \bmod
2^{32}$ yields eight FP4 weights for PRQ2 and four for PRQ3. PRQ1 uses two such multiply-adds with
different constants to produce sixteen weights, avoiding a 64-bit multiply. 
The scale is replicated to the tensor cores'
16-element granularity in registers. Each kernel has an \emph{A4} variant for NVFP4
activations and an \emph{A16} variant for BF16 activations, and tile shapes are tuned per matrix
shape and token count.

\subsection{Kernel Performance}
\label{sec:kernel-perf}

\paragraph{Setup.}
We benchmark the standalone kernels on DGX Spark, timing the two MLP projections of one expert
from each of five models (Nemotron~3.5 Super and Lightning, Gemma~4 26B, Qwen~3.8 Flash-Next and
DeepSeek~V4 Flash; shapes in Table~\ref{tab:kernel-shapes}) for $T = 1$ to $4096$ tokens per call,
which covers both the bandwidth-bound and the compute-bound regime. Variants with FP4 activations
(A4) are compared with the CUTLASS NVFP4 kernel, and variants with BF16 activations (A16) with BF16
\texttt{torch.mm}. We report the median latency over repeated runs, summed over the two
projections.

\begin{table}[t]
\centering
\small
\setlength{\tabcolsep}{4pt}
\caption{Kernel speedup on DGX Spark: range over five models of the combined latency of the two
MLP projections. A4 kernels are compared with NVFP4, A16 kernels with BF16.}
\label{tab:kernel-spark}
\begin{tabular}{rccc}
\toprule
Tokens & PRQ1 & PRQ2 & PRQ3 \\
\midrule
\multicolumn{4}{l}{\emph{FP4 activations, speedup over NVFP4}} \\
1    & 2.16--3.72 & 1.63--2.33 & 1.47--1.68 \\
32   & 2.17--3.66 & 1.75--2.33 & 1.49--1.67 \\
128  & 1.24--2.81 & 1.16--2.10 & 0.93--1.51 \\
512  & 1.22--1.47 & 1.19--1.36 & 1.13--1.22 \\
4096 & 1.08--1.25 & 1.02--1.20 & 1.00--1.21 \\
\midrule
\multicolumn{4}{l}{\emph{BF16 activations, speedup over BF16}} \\
1    & 3.74--9.66 & 3.24--6.38 & 2.63--4.68 \\
32   & 2.64--8.22 & 2.40--6.44 & 2.20--4.75 \\
128  & 2.50--3.23 & 2.36--3.15 & 2.12--2.98 \\
512  & 1.30--1.60 & 1.31--1.47 & 1.28--1.60 \\
4096 & 1.07--1.34 & 0.92--1.38 & 0.97--1.18 \\
\bottomrule
\end{tabular}
\vspace{-20pt}
\end{table}

\paragraph{Bandwidth-bound regime.}
Table~\ref{tab:kernel-spark} summarizes the results. At one token, the regime of autoregressive
decoding, the GEMM is bound by how fast weights can be read, and the speedup grows with the
reduction in weight bytes relative to NVFP4 (4.2$\times$, 2.2$\times$ and 1.5$\times$ for PRQ1,
PRQ2 and PRQ3): PRQ1 is 2.2--3.7$\times$ faster, PRQ2 1.6--2.3$\times$ and PRQ3 1.5--1.7$\times$.
The ordering PRQ1 $>$ PRQ2 $>$ PRQ3 holds for every model up to 32 tokens, which shows that the
register decode does not erase the bandwidth saving even at one bit per weight. Against the
BF16 \texttt{torch.mm} baseline the gain is larger, up to 9.7$\times$ for PRQ1.

\paragraph{Compute-bound regime.}
With more tokens each weight is reused across more activations and the kernel becomes
compute-bound. At 512 tokens all three formats remain 1.1--1.5$\times$ faster than NVFP4, and at
4096 tokens PRQ1 remains faster than NVFP4 on every model (1.08--1.25$\times$). PRQ falls below
parity in only 5 of the 180 measured cases, by at most 8\%, all at 128 tokens or more. PRQ is thus
substantially faster in the bandwidth-bound regime that governs token generation and at least on
par with the NVFP4 and BF16 baselines elsewhere.

\subsection{End-to-End Performance}
\label{sec:e2e}

\paragraph{Setup.}
We integrate the kernels into vLLM and measure time to first token (TTFT) and output tokens per
second (TPS) on DGX Spark for three models: Gemma~4 26B-A4B, Qwen~3.8 27B and Nemotron~3.5 Super,
quantizing the layers listed in Table~\ref{tab:quantized-layers}. We compare BF16, NVFP4, IQ2,
PRQ2 and PRQ1 over input lengths of 1K to 128K tokens with 4K output tokens, and over batch sizes
2 to 16.

\paragraph{Faster generation than NVFP4 and BF16.}
Figure~\ref{fig:e2e-spark} shows the results relative to NVFP4. PRQ raises generation throughput most where the quantized weights dominate what is read per
token. On Qwen~3.8 27B, where every MLP is quantized, PRQ2 and PRQ1 deliver 15--27\% and 20--38\%
more tokens per second than NVFP4 across the sweep, and 1.7--2.4$\times$ the throughput of BF16.
On Nemotron~3.5 Super, PRQ1 is 13--14\% faster than NVFP4 for a single request and up to 31\%
faster at batch size 4. On Gemma~4, PRQ1 gains 6--8\% for a single request and is at parity with
NVFP4 at larger batch sizes.

\paragraph{Faster prefill than IQ2 at the same bit rate.}
IQ2 and PRQ2 store weights at the same rate, and their generation throughput is close, with PRQ2
ahead by 6--8\% on Qwen~3.8 27B. They differ sharply in prefill. IQ2's time to first token is
1.2--1.8$\times$ that of PRQ2 at 8K input tokens and 1.06--1.42$\times$ at 128K; on Qwen~3.8 27B
it is slower even than BF16. PRQ stays within 5\% of NVFP4's time to first token on Gemma~4 and
Qwen~3.8 27B, and lowers it by 11--15\% on Nemotron~3.5 Super at 8K to 128K input tokens, because
its weights decode directly into FP4 operands and use the same tensor cores.

%% file: appendix.tex
\makeatletter
\setlength{\@fptop}{0pt}
\setlength{\@fpsep}{12pt}
\setlength{\@fpbot}{0pt plus 1fil}
\setlength{\@dblfptop}{0pt}
\setlength{\@dblfpsep}{12pt}
\setlength{\@dblfpbot}{0pt plus 1fil}
\def\@textbottom{\vskip 0pt plus 1fil}
\let\@texttop\relax
\makeatother

\section{Method}

\subsection{Weight Distortion and Gaussian Rate--Distortion}

Consider a linear layer with weight matrix $W \in \mathbb{R}^{d \times a}$
and activation vector $X \in \mathbb{R}^{d \times 1}$, producing output
$Y = X^\top W$. Since columns of $W$ can be quantized independently
without loss of generality for $d \gg
1$~\citep[Section~IV]{ordentlich2026highratequantizedmatmul}, we
analyze distortion for a single column $w \in \mathbb{R}^{d}$:
\begin{align}
D &= \frac{1}{d}\mathbb{E}\bigl[ (X^\top(w - \hat{w}))^2 \bigr]
= \frac{1}{d}(w - \hat{w})^\top \Sigma_X\, (w - \hat{w}),
\label{eqn:distortion}
\end{align}
where $\Sigma_X = \mathbb{E}[XX^\top]$.
Squared error is justified as a distortion measure by the linearity
of quantization error
propagation~\citep[Thm.~1]{alistarh2024linearityquant},
and is the optimization objective used by leading sub-4-bit methods
including QuIP\#~\cite{tseng2024quip}, AQLM~\cite{aqlm},
GPTVQ~\cite{van2024gptvq}, QTIP~\cite{tseng2024qtip},
and WaterSIC~\cite{lifar2026watersic}.

Following the standard analytical model
of~\cite{ordentlich2026highratequantizedmatmul,lifar2026watersic},
we model weight vectors as $w \sim \mathcal{N}(0, I_d)$.
While LLM weight distributions are not exactly Gaussian, we verify
that the format ranking predicted by this analysis matches
measurements on DeepSeek~R1 routed expert weights
(Section~\ref{sec:experiments}).

Under this model, at high rate the information-theoretic
optimum---assuming the decoder knows
$\Sigma_X$---is the classical waterfilling
solution (cf.~\citep[Section~26.1.2]{polyanskiy2025infotheory},
and~\citep[Section~IV]{ordentlich2026highratequantizedmatmul} for the
exact expression without the high-rate assumption):
\begin{align}
D^*_{\mathrm{hr}}(R) = (\det\Sigma_X)^{1/d}\, 2^{-2R}.
\label{eqn:waterfill_high_rate}
\end{align}
Without $\Sigma_X$-adaptive encoding or decoding, a standard nearest
neighbor vector quantizer can achieve only
\begin{align}
D_{\mathrm{iso}}(R) = \frac{\operatorname{tr}(\Sigma_X)}{d}\, 2^{-2R}.
\label{eqn:distortion_isotropic}
\end{align}
The gap between~\eqref{eqn:waterfill_high_rate}
and~\eqref{eqn:distortion_isotropic} is precisely the AM--GM gap on
the eigenvalues of $\Sigma_X$---the domain of adaptive rounding
methods such as
GPTQ~\cite{frantar2022gptq},
AdaRound~\cite{nagel2020adaround},
DiscQuant~\cite{chee2025discquant}, and
WaterSIC~\cite{lifar2026watersic},
which is orthogonal to our contribution.

Our focus is the \emph{base format}: the vector quantization codebook
used \emph{after} any adaptive rounding. The case $\Sigma_X = cI$
isolates base format quality: \eqref{eqn:distortion} reduces to
$(c/d)\|w - \hat{w}\|^2$, the constant $c$ cancels in relative
comparisons, adaptive rounding provides no benefit, and all accuracy
rests on the codebook.
The relevant metric is then the normalized Gaussian mean squared error
(NMSE):
\begin{equation}
\text{NMSE} = \frac{1}{d}\mathbb{E}\|w - \hat{w}\|^2, \quad
w \sim \mathcal{N}(0, I_d),
\label{eqn:gaussian_nmse}
\end{equation}
benchmarked against the Shannon rate--distortion limit
$2^{-2R}$~\cite{shannon1959coding}. In the following sections, we use
Gaussian NMSE as the guiding metric for format design.

\subsection{Classical Rate--Distortion and Vector Quantization}

A vector quantizer maps a source vector $w \in \mathbb{R}^d$ to the
nearest codeword in a codebook $\mathcal{C} \subset \mathbb{R}^d$
of size $|\mathcal{C}| = 2^b$, at rate $R = b/d$ bits per element.
For a Gaussian source $w \sim \mathcal{N}(0, I_d)$, Shannon's
rate--distortion function gives the information-theoretic minimum
NMSE at any rate~\cite{shannon1959coding}:
\begin{equation}
D_{\mathrm{Shannon}}(R) = 2^{-2R}.
\label{eqn:shannon_rd}
\end{equation}

At high rate, the NMSE of an optimal $d$-dimensional vector quantizer
satisfies $D_{\mathrm{VQ}}(R,d) = c_d \cdot 2^{-2R}$ where
$c_d \geq 1$ is the Zador--Gersho constant~\cite{zador1982asymptotic} (see \citep[eq.~(30)]{gray1998quantization} for a survey).
We know that $c_d \to 1$ as $d \to \infty$~\cite{shannon1959coding}.
Shannon's random coding argument shows that this optimality is
achieved without structured codebooks:

\begin{theorem}[Shannon~\cite{shannon1959coding}]
\label{thm:random_codebook}
Let $w \sim \mathcal{N}(0, I_d)$ and let $\mathcal{C} = \{c_1,
\dots, c_{2^{b}}\}$ with each
$c_i \overset{\mathrm{i.i.d.}}{\sim}
\mathcal{N}(0, (1 - 2^{-2b/d})\, I_d)$.
Define the nearest-neighbor quantizer
$q(w) = \arg\min_{c \in \mathcal{C}} \|w - c\|^2$. Then for any
fixed rate $R = b/d > 0$ and any fixed $\epsilon > 0$,
\begin{equation}
\Pr\!\left[\,
  \frac{1}{d}\|w - q(w)\|^2 > 2^{-2R} + \epsilon
\,\right] \;\to\; 0
\quad \text{as } d \to \infty,
\label{eqn:random_codebook}
\end{equation}
where the probability is over both $w$ and $\mathcal{C}$.
\end{theorem}

See~\citep[Ch.~24--25]{polyanskiy2025infotheory} for a modern
treatment. The practical significance of
Theorem~\ref{thm:random_codebook} is that optimal algebraic structure
is unnecessary: at sufficient dimension, a random codebook suffices.
The key question is how quickly the convergence occurs, and whether
the required dimension is practically achievable---which we address
in the following sections.

\subsection{Random Codebooks vs.\ Structured Quantizers}

Theorem~\ref{thm:random_codebook} guarantees that random codebooks
achieve the Shannon bound as $d \to \infty$, but does not specify
how quickly. To quantify the finite-dimensional gap, we decompose
the Zador--Gersho constant $c_d$ from the previous section.

At high rate, the Gaussian NMSE of a $d$-dimensional quantizer
factorizes as~\citep[eq.~(30)]{gray1998quantization}
\begin{equation}
\text{NMSE}(R, d)
  = G_d \cdot \sigma_d \cdot 2^{-2R},
\qquad
c_d = G_d \cdot \sigma_d,
\label{eqn:nmse_factored}
\end{equation}
where $G_d$ is the normalized second moment of the
quantizer cells and
$\sigma_d = 2\pi\bigl(1 + \tfrac{2}{d}\bigr)^{(d+2)/2}$
is a source-dependent factor common to all quantizers in
dimension~$d$, computed from the Gaussian density
via~\citep[eq.~(30)]{gray1998quantization}.
This factorization is asymptotically exact as $R \to \infty$
and provides a sufficiently accurate approximation for
$R \geq 2$~\citep[Section~I]{ordentlich2026highratequantizedmatmul}, \cite{gray1998quantization}.

\paragraph{Zador's bounds.}
Zador~\cite{zador1982asymptotic} proved asymptotically matching
bounds on the normalized second moment:
\begin{align}
G_d^{\mathrm{lb}}
  &= \frac{\Gamma(d/2+1)^{2/d}}{(d+2)\,\pi},
\label{eqn:zador_lb} \\
G_d^{\mathrm{ub}}
  &= \frac{\Gamma(d/2+1)^{2/d}\;\Gamma(1+2/d)}{d\,\pi},
\label{eqn:zador_ub}
\end{align}
where the lower bound is the sphere packing bound and the upper
bound is achieved by random codebooks.
For the best known lattice in dimension~$d$, the values of
$G_d^{\mathrm{lat}}$ are tabulated
in~\cite{conway2013sphere,pookkolb2025lattice}.

Table~\ref{tab:2x_dimension} compares
$c_d^{\mathrm{lb}} = G_d^{\mathrm{lb}} \cdot \sigma_d$---a lower
bound on the gap-to-Shannon of \emph{any} quantizer in
dimension~$d$---with
$c_{2d}^{\mathrm{ub}} = G_{2d}^{\mathrm{ub}} \cdot \sigma_{2d}$,
the gap achieved by a random codebook in dimension~$2d$.

\begin{table}[H]
\centering
\caption{Dimension doubling from Zador's bounds: the gap
to Shannon ($c_d$) of any quantizer in dimension $d$ vs.\ a random
codebook in dimension $2d$. Best known lattice values
from~\cite{conway2013sphere,pookkolb2025lattice} shown for
reference.}
\label{tab:2x_dimension}
\begin{tabular}{@{}cccc@{}}
\toprule
$d$ & $c_d^{\mathrm{lb}}$ (any quantizer)
    & $c_d^{\mathrm{lat}}$ (best lattice)
    & $c_{2d}^{\mathrm{ub}}$ (random) \\
\midrule
 4 & 1.59 & 1.62\;($D_4$)                          & 1.53 \\
 8 & 1.35 & 1.37\;($E_8$)                           & 1.28 \\
16 & 1.21 & 1.24\;($\Lambda_{16}$, Barnes--Wall)     & 1.15 \\
24 & 1.15 & 1.17\;($\Lambda_{24}$, Leech)            & 1.11 \\
\bottomrule
\end{tabular}
\end{table}

In every row,
$c_{2d}^{\mathrm{ub}} < c_d^{\mathrm{lb}} \leq c_d^{\mathrm{lat}}$:
a random codebook in dimension $2d$ achieves lower high-rate
Gaussian NMSE than \emph{any possible} quantizer in
dimension~$d$, not merely the best known lattice.
This is not a coincidence:

\begin{theorem}[Dimension doubling]
\label{thm:doubling}
For all integers $d \geq 3$,
\begin{equation}
  c_{2d}^{\mathrm{ub}}
  \;=\;
  G_{2d}^{\mathrm{ub}} \cdot \sigma_{2d}
  \;<\;
  G_d^{\mathrm{lb}} \cdot \sigma_d
  \;=\;
  c_d^{\mathrm{lb}}\,,
\label{eqn:doubling}
\end{equation}
where $G_d^{\mathrm{lb}}$, $G_d^{\mathrm{ub}}$ are Zador's
bounds~\eqref{eqn:zador_lb}--\eqref{eqn:zador_ub} and
$\sigma_d = 2\pi\bigl(1 + \tfrac{2}{d}\bigr)^{(d+2)/2}$.
\end{theorem}

\noindent
The bound $d \geq 3$ is sharp: the inequality reverses at
$d = 1$ and $d = 2$.

\noindent
\textbf{Interpretation.}
At rate $R$ bits per element, a quantizer in
$\mathbb{R}^d$ uses a codebook of $2^{dR}$ vectors, while one in
$\mathbb{R}^{2d}$ uses $2^{2dR}$---the \emph{square} of the
codebook size.
Theorem~\ref{thm:doubling} asserts that this exponential
increase, deployed as a structureless random codebook, more
than compensates for any lattice or codebook engineering in
the lower dimension.
In the high-rate regime, no vector quantizer in
$\mathbb{R}^d$---however carefully designed---can match the
Gaussian NMSE of a random codebook in $\mathbb{R}^{2d}$ at the
same rate.

\subsection{Proof of Theorem~\ref{thm:doubling}}
\label{app:doubling}

\begin{proof}
Define the ratio
\begin{equation}
f(d)
  \;\triangleq\;
  \frac{c_{2d}^{\mathrm{ub}}}{c_d^{\mathrm{lb}}}
  \;=\;
  \underbrace{
    \frac{(d+2)\,\Gamma(d+1)^{1/d}\,\Gamma(1+\tfrac{1}{d})}
         {2d\,\Gamma(\tfrac{d}{2}+1)^{2/d}}
  }_{A(d)}
  \;\cdot\;
  \underbrace{
    \frac{(1+\tfrac{1}{d})^{d+1}}
         {(1+\tfrac{2}{d})^{(d+2)/2}}
  }_{B(d)}.
\label{eqn:f_ratio}
\end{equation}
The theorem asserts $f(d) < 1$ for all integers $d \geq 3$.
Taking logarithms:
\begin{equation}
\ln f(d)
  = \underbrace{
      \ln\!\tfrac{d+2}{2d}
      + \tfrac{1}{d}\ln\Gamma(d\!+\!1)
      + \ln\Gamma(1\!+\!\tfrac{1}{d})
      - \tfrac{2}{d}\ln\Gamma(\tfrac{d}{2}\!+\!1)
    }_{\ln A(d)}
  + \underbrace{
      (d\!+\!1)\ln(1\!+\!\tfrac{1}{d})
      - \tfrac{d+2}{2}\ln(1\!+\!\tfrac{2}{d})
    }_{\ln B(d)}.
\label{eqn:ln_f}
\end{equation}
We show $\ln f(d) < 0$ by deriving a rigorous upper bound.

\paragraph{Small \texorpdfstring{$d$}{d}
(\texorpdfstring{$4 \leq d \leq 14$}{4 <= d <= 14}).}
Direct computation at 50-digit precision (\texttt{mpmath})
gives $f(3)=0.9857\dots, f(4) = 0.9620\dots, f(5) = 0.9525\dots, \ldots, f(14) = 0.9525$,
all strictly less than~$1$.

\paragraph{Large \texorpdfstring{$d$}{d}
(\texorpdfstring{$d \geq 15$}{d >= 15}).}
Stirling's series~\citep[\S5.11(i)]{dlmf} gives,
for all real $x > 0$:
\begin{equation}
\ln\Gamma(x+1)
  = x\ln x - x + \tfrac{1}{2}\ln(2\pi x) + \theta(x),
\qquad
\frac{1}{12x+1} < \theta(x) < \frac{1}{12x}.
\label{eqn:stirling}
\end{equation}
The upper bound follows from the alternating-series
property of the Stirling remainder~\citep[\S5.11(ii)]{dlmf};
the tighter lower bound is due to
Robbins~\cite{robbins1955}.

\noindent
We now bound each term in~\eqref{eqn:ln_f}.

\medskip\noindent
\emph{Bounding $\ln A(d)$.}\;
Applying~\eqref{eqn:stirling} to $\Gamma(d+1)$ with the upper
bound on $\theta(d)$, and to $\Gamma(d/2+1)$ with the lower bound
on $\theta(d/2)$, the leading logarithmic terms combine with the
prefactor:
\begin{equation}
\ln\!\tfrac{d+2}{2d}
+ \ln d - \ln\!\tfrac{d}{2}
\;=\; \ln\!\bigl(1+\tfrac{2}{d}\bigr)
\;\leq\; \tfrac{2}{d},
\label{eqn:log_combine}
\end{equation}
where the first equality is algebraic and the inequality is
$\ln(1+x) \leq x$.
The remaining Stirling contributions are:
\begin{align}
\tfrac{1}{d}\bigl[\ln\Gamma(d\!+\!1) - d\ln d + d\bigr]
  &\leq \frac{\ln(2\pi d)}{2d}
    + \frac{1}{12d^2},
\label{eqn:stirling_d_rest} \\
\tfrac{2}{d}\bigl[\ln\Gamma(\tfrac{d}{2}\!+\!1)
  - \tfrac{d}{2}\ln\!\tfrac{d}{2} + \tfrac{d}{2}\bigr]
  &\geq \frac{\ln(\pi d)}{d}
    + \frac{2}{d(6d+1)}.
\label{eqn:stirling_half_rest}
\end{align}
For $\ln\Gamma(1+1/d)$, the alternating
series~\citep[\S5.7(i)]{dlmf}
$\ln\Gamma(1+x) = -\gamma x + \sum_{k=2}^{\infty}
(-1)^k\zeta(k)\,x^k/k$ truncated after the positive $k\!=\!2$
term gives:
\begin{equation}
\ln\Gamma(1+\tfrac{1}{d})
  \leq -\gamma/d + \pi^2/(12d^2).
\label{eqn:gamma_1pd}
\end{equation}

\medskip\noindent
\emph{Bounding $\ln B(d)$.}\;
Truncating the alternating series
$\ln(1+x) = x - x^2/2 + x^3/3 - \cdots$ after a positive term
(upper bound) or negative term (lower bound):
\begin{align}
(d+1)\ln(1+\tfrac{1}{d})
  &\leq 1 + \frac{1}{2d} - \frac{1}{6d^2} + \frac{1}{3d^3},
  \label{eqn:exp1_upper} \\
\tfrac{d+2}{2}\ln(1+\tfrac{2}{d})
  &\geq 1 + \frac{1}{d} - \frac{2}{d^2}.
  \label{eqn:exp2_lower}
\end{align}

\medskip\noindent
\emph{Assembly.}\;
Substituting
\eqref{eqn:log_combine}--\eqref{eqn:exp2_lower}
into~\eqref{eqn:ln_f}, the constant terms from the exponential
bounds cancel ($+1-1=0$) and we collect $O(1/d)$ and $O(1/d^2)$
contributions (dropping the negative
$-2/(d(6d\!+\!1))$ from~\eqref{eqn:stirling_half_rest}):
\begin{itemize}
\item $O(1/d)$:\;
  $\tfrac{2}{d}
  + \tfrac{\ln 2 - \ln\pi}{2d}
  - \tfrac{\gamma}{d}
  + \tfrac{1}{2d}
  - \tfrac{1}{d}
  - \tfrac{\ln d}{2d}
  \leq \tfrac{1.394 - \ln d}{2d}$,
\item $O(1/d^2)$ and smaller:\;
  $\tfrac{1}{12d^2}
  + \tfrac{\pi^2}{12d^2}
  - \tfrac{1}{6d^2}
  + \tfrac{2}{d^2}
  + \tfrac{1}{3d^3}
  \leq \tfrac{3}{d^2}$
  \quad (for $d \geq 15$).
\end{itemize}
Rounding the $O(1/d)$ coefficient up:
\begin{equation}
\ln f(d)
  \;\leq\;
  U(d)
  \;\leq\;
  \frac{1.4 - \ln d}{2d} + \frac{3}{d^2}.
\label{eqn:U_bound}
\end{equation}
Define $g(d) = 1.4\,d - d\ln d + 6$, so that
$U(d) \leq g(d)/(2d^2)$.
Since $g'(d) = 0.4 - \ln d < 0$ for all $d \geq 2$, $g$ is
strictly decreasing; and $g(15) = 21 - 15\ln 15 + 6 < -13 < 0$.
Therefore $g(d) < 0$, and hence $\ln f(d) < 0$, for all
$d \geq 15$.

Combining both cases, $f(d) < 1$ for all $d \geq 4$.

\end{proof}

\begin{remark}
Numerically, the minimum of $f$ over the integers occurs at
$d = 8$ ($f \approx 0.947$); for $d \geq 9$, $f(d)$ increases
monotonically towards~$1$.
\end{remark}

\begin{remark}
The factor of~$2$ in Theorem~\ref{thm:doubling} is
conservative: numerically, the minimum dimension~$m$ such
that $c_m^{\mathrm{ub}} < c_d^{\mathrm{lb}}$ satisfies
$m \approx d + d/\!\ln d$ (e.g., $m = 123$ at $d = 100$).
Any fixed multiplicative increase $d \mapsto (1+\epsilon)\,d$
suffices for $d$ large enough.
\end{remark}

\subsection{PRNG Insensitivity}
\label{sec:prng_insensitivity}

A practical concern is whether NMSE depends on the PRNG used to construct the codebook.
We fix the E2M1 alphabet at $d = 8$ and rate $R = 2$ (the
operating point of our CUDA kernels) and build codebooks
deterministically: for each seed
$s \in \{0, 1, \ldots, 2^{Rd} - 1\}$, we evaluate a PRNG $c(s)$
and interpret its first $4d = 32$ output bits as $8$ E2M1
nibbles, yielding one codeword.
Because E2M1 encodes $+0$ and $-0$ as distinct nibbles that map
to the same float value, the effective codebook may contain
duplicate vectors (see Remark~\ref{rmk:collisions} below).
The codebook is the complete
image of $c$ over the seed space---at most $2^{16} = 65536$
distinct entries.
NMSE is computed over $2^{20}$ i.i.d.\
$\mathcal{N}(0, I_8)$ test vectors with optimization over a
global scale in
E4M3 format~\cite{micikevicius2022fp8}
(4 exponent, 3 mantissa bits).
Measurements are empirically stable to two decimal places in
$\log_2(\text{NMSE})$.

Table~\ref{tab:prng} compares four structurally different PRNGs.
All four yield $\log_2(\text{NMSE}) = -3.37$
(Shannon limit: $-4.0$).

\begin{table}[H]
\centering
\caption{PRNG insensitivity at $d = 8$, $R = 2$.}
\label{tab:prng}
\begin{tabular}{@{}lc@{}}
\toprule
PRNG & $\log_2(\text{NMSE})$ \\
\midrule
\textbf{LCG (32-bit)}~\cite{numericalrecipes2007} & $\mathbf{-3.37}$ \\
SHA-256                & $-3.37$ \\
xoshiro256**~\cite{blackman2021scrambled}           & $-3.37$ \\
PCG64~\cite{oneill2014pcg}                  & $-3.37$ \\
\bottomrule
\end{tabular}
\end{table}

At $d = 4$ ($2^8 = 256$ codewords), some PRNG-dependent
variation is visible (${\sim}0.1$ in $\log_2(\text{NMSE})$);
by $d = 6$ ($2^{12} = 4096$ codewords) the spread shrinks
below $0.02$, and at $d = 8$ all four agree to measurement
precision.
This is explained by concentration of measure:
$2^{Rd}$ points in $\mathbb{R}^d$ cover the Gaussian source
nearly as well as an i.i.d.\ sample once $2^{Rd}$ is
sufficiently large relative to the dimension.
The PRNG need only produce nibbles without extreme bias.
In particular, the single multiply-add of the LCG
($s \mapsto 1664525 \cdot s + 1013904223 \bmod 2^{32}$) used in
our kernels at bitrate 2 matches a cryptographic hash on NMSE to within
measurement precision.

\begin{remark}[Codebook collisions from signed zero]
\label{rmk:collisions}
Because E2M1 encodes $+0$ and $-0$ as distinct nibbles that map
to the same float, some PRNG codebooks contain duplicate
codeword vectors: at $d = 8$, $R = 2$, SHA-256 has 3
collisions and xoshiro256**/PCG64 each have 1, out of $M = 65536$
entries.  The LCG codebook happens to have none.
This is consistent with the birthday paradox: collapsing
$\pm 0$ leaves $15$ distinct float values per element, so the
number of distinct $d$-dimensional codewords is $15^d$.
The expected collision count is
$\binom{M}{2}/15^d \approx M^2/(2 \cdot 15^d) \approx 0.84$
at $d = 8$, since $M = 2^{16} \approx 1.3 \times 15^{d/2}$
places us squarely at the birthday threshold.
Observing $0$--$3$ collisions across PRNGs is thus expected,
and has no measurable effect on NMSE.
\end{remark}

\subsection{Finite-Alphabet Rate-Distortion}
\label{sec:finite_alphabet}

The preceding analysis assumes codebooks drawn from continuous
$\mathbb{R}^d$.  In practice, each codeword element is stored
in a hardware floating-point format---E2M1, E1M2, E3M0,
etc.---so the reconstruction alphabet is a \emph{finite} set
$\mathcal{A} \subset \mathbb{R}$ of $K$ levels determined by the
format specification (sign bit, exponent width~$x$, mantissa
width~$y$; total element width $1{+}x{+}y$ bits).

This changes the information-theoretic problem.
Let $X \sim \mathcal{N}(0, 1)$ and let $\mathcal{A}$ be a
finite output alphabet with $K = |\mathcal{A}|$ levels.
The \emph{finite-alphabet rate-distortion function} is
\begin{equation}
  D^*_{\mathcal{A}}(R)
  \;=\;
  \inf_{\substack{P_{Y|X}:\; Y \in \mathcal{A} \\
                  I(X;Y) \leq R}}
  \mathbb{E}\bigl[(X - Y)^2\bigr],
\label{eqn:finite_rd}
\end{equation}
where the infimum is over all stochastic maps from $X$
to $\mathcal{A}$ satisfying the mutual information
constraint~\citep[Chapter~24]{polyanskiy2025infotheory}.
The infimum implicitly optimizes the output marginal
$q(y) = \mathbb{E}_X[P_{Y|X}(y \mid X)]$.
For i.i.d.\ random codebooks whose elements are drawn
from a fixed generation distribution~$q$ over~$\mathcal{A}$,
the correct asymptotic distortion
limit~\citep[Theorem~1]{lapidoth1997mismatch} is the
\emph{type-optimized} R-D function
\begin{equation}
  D_{\infty}(R)
  \;=\;
  \inf_{\substack{P_{Y|X}:\; Y \in \mathcal{A} \\
      \mathbb{E}_X\bigl[D_{\mathrm{KL}}(P_{Y|X}(\cdot \mid X)
        \,\|\, q)\bigr] \leq R}}
  \mathbb{E}\bigl[(X - Y)^2\bigr],
\label{eqn:type_opt_rd}
\end{equation}
where the constraint penalizes deviation from~$q$ via the
combined cost $I(X;Y) + D_{\mathrm{KL}}(P_Y \| q) \leq R$.
A method-of-types
argument~\citep[Chapter~25]{polyanskiy2025infotheory} shows
that the encoder in a large i.i.d.\ codebook can exploit
``atypical'' codewords---whose element distribution~$p$
deviates from~$q$---at a rate penalty
$D_{\mathrm{KL}}(p \| q)$.  Optimizing over~$p$ yields
$D_{\infty}(R) \geq D^*_{\mathcal{A}}(R)$; the gap
measures the price of the generation marginal~$q$.
By a standard product
argument~\citep[Chapter~24]{polyanskiy2025infotheory},
these per-element bounds apply to
$d$-dimensional codebooks $\mathcal{A}^d$ at rate $R$ bits
per element for all $d$.
Thus, $D_\infty(R)$ is the correct asymptotic limit for i.i.d.\ codebooks from~$q$.

\paragraph{Relation to Shannon's bound.}
Shannon's classical rate-distortion function
$D^*(R) = 2^{-2R}$ optimizes over a continuous reconstruction
alphabet.  For any finite $\mathcal{A}$,
$D_{\infty}(R) \geq D^*_{\mathcal{A}}(R) \geq D^*(R)$:
the finite alphabet and the generation marginal~$q$
each add cost.  The gaps quantifies the cost of the hardware
constraint of the native alphabet, the software constraint of direct interpretation of pseudorandomness, and depends on both the alphabet geometry (level
spacing) and the target rate.

\paragraph{Numerical computation.}
We compute $D_\infty(R)$ by solving the Lagrangian
dual of~\eqref{eqn:type_opt_rd}.
At inverse temperature $\beta > 0$, the optimal test channel
is the Gibbs form with~$q$ as frozen base measure:
$P^*_{Y|X}(y \mid x) \propto q(y)\,\exp\!\bigl(-\beta(x-y)^2\bigr)$.
No bias parameters or root-finding are
needed---the output marginal $P_Y$ is left free to deviate
from~$q$, and the effective rate
$R_{\mathrm{eff}} = \mathbb{E}_X\bigl[D_{\mathrm{KL}}(P_{Y|X}(\cdot \mid X) \| q)\bigr]$
is evaluated directly.
For each~$s$, we bisect on~$\beta$ to hit the target rate.
For comparison, we also compute $D^*_{\mathcal{A}}(R)$ via
unconstrained Blahut-Arimoto~\cite{blahut1972computation,arimoto1972algorithm}:
$P(y \mid x) \propto q(y)\exp(-\beta(x{-}y)^2)$,
$q_{\mathrm{new}}(y) = \mathbb{E}_X[P(y \mid X)]$, iterated
until $\|q_{\mathrm{new}} - q\|_\infty < 10^{-10}$.
Expectations over the Gaussian source are evaluated by
Gauss--Hermite quadrature~\citep[\S4.6]{numericalrecipes2007} with 100 nodes; we verify that
increasing to 150 nodes changes $\log_2 D$ by less than
$10^{-3}$.
The scale parameter~$s$ (mapping the format's base levels
to $y_k = s \cdot a_k$) is optimized via a grid search at
each~$\beta$, with the grid centered on
$s_{\mathrm{est}} = 1 / \mathrm{rms}(\mathcal{A})$
(since $X \sim \mathcal{N}(0,1)$).

\paragraph{Codebook generation marginal.}
Each ExMy format maps $2^{1+x+y}$ raw bit patterns to $K$
unique levels.  When $x + y \geq 1$, the patterns $+0$ and
$-0$ map to the same level $0$, giving it twice the
probability mass under a uniform raw-index distribution.
We use this hardware and software-faithful distribution as the generation
marginal~$q$ in~\eqref{eqn:type_opt_rd}, so that the bound
reflects the true cost of the format as implemented in
silicon with directly interpreted pseudorandomness.\footnote{Ignoring the $\pm 0$ degeneracy and
treating $0$ as a single codeword would undercount the
entropy cost and produce an optimistic bound.}

\paragraph{The shortlist.}
Table~\ref{tab:shortlist} computes $D_{\infty}(R)$
at rate $R = 2$ bits per element for all distinct ExMy
formats from 4-bit ($x{+}y = 3$) through 8-bit
($x{+}y = 7$).
Since E0M$y$ and E1M$(y{-}1)$ produce the same $K$
uniformly spaced levels up to a power-of-2 scale factor,
they are R-D equivalent; the table lists them jointly
(e.g., E1M6\,/\,E0M7).
Note that E0M7 corresponds to sign-magnitude INT8, not
two's complement.  Sign-magnitude is in fact slightly
superior: at $R=2$, E0M3 achieves
$\log_2 D_\infty = -3.67$ versus $-3.59$ for two's
complement INT4 ($K\!=\!16$), because the symmetric grid
and doubled mass on~$0$ better match the Gaussian source.
The gap narrows at 8~bits ($-3.64$ vs $-3.63$) as the
asymmetry becomes a smaller fraction of the range.

\begin{table}[H]
\centering
\caption{Type-optimized rate-distortion $D_\infty(R)$ at
$R = 2$ bits/element for all distinct ExMy formats from
4-bit to 8-bit.
$D_\infty$ is the asymptotic NMSE limit of random codebooks
whose elements are drawn i.i.d.\ from~$q$ (uniform over raw
indices); see~\eqref{eqn:type_opt_rd}.
Shannon continuous-alphabet bound:
$\log_2 D^* = -4.00$.
Best format per tier in \textbf{bold}.}
\label{tab:shortlist}
\begin{tabular}{@{}clccc@{}}
\toprule
Tier & Format & $K$ & $\log_2 D_{\infty}$ &
  $\log_2 D_{\infty} + 4$ \\
\midrule
\multirow{3}{*}{4-bit}
  & \textbf{E2M1} & 15  & $\mathbf{-3.87}$ & 0.13 \\
  & E1M2 / E0M3    & 15  & $-3.67$           & 0.33 \\
  & E3M0           & 15  & $-3.38$           & 0.62 \\
\midrule
\multirow{4}{*}{5-bit}
  & \textbf{E2M2} & 31  & $\mathbf{-3.90}$ & 0.10 \\
  & E1M3 / E0M4    & 31  & $-3.66$           & 0.34 \\
  & E3M1           & 31  & $-3.48$           & 0.52 \\
  & E4M0           & 31  & $-2.87$           & 1.13 \\
\midrule
\multirow{5}{*}{6-bit}
  & \textbf{E2M3} & 63  & $\mathbf{-3.90}$ & 0.10 \\
  & E1M4 / E0M5    & 63  & $-3.65$           & 0.35 \\
  & E3M2           & 63  & $-3.49$           & 0.51 \\
  & E4M1           & 63  & $-2.92$           & 1.08 \\
  & E5M0           & 63  & $-2.44$           & 1.56 \\
\midrule
\multirow{6}{*}{7-bit}
  & \textbf{E2M4} & 127 & $\mathbf{-3.91}$ & 0.09 \\
  & E1M5 / E0M6    & 127 & $-3.64$           & 0.36 \\
  & E3M3           & 127 & $-3.48$           & 0.52 \\
  & E4M2           & 127 & $-2.92$           & 1.08 \\
  & E5M1           & 127 & $-2.48$           & 1.52 \\
  & E6M0           & 127 & $-2.11$           & 1.89 \\
\midrule
\multirow{7}{*}{8-bit}
  & \textbf{E2M5}  & 253 & $\mathbf{-3.90}$ & 0.10 \\
  & E1M6 / E0M7    & 253 & $-3.64$           & 0.36 \\
  & E3M4           & 253 & $-3.49$           & 0.51 \\
  & E4M3           & 253 & $-2.93$           & 1.07 \\
  & E5M2           & 253 & $-2.49$           & 1.51 \\
  & E6M1           & 253 & $-2.17$           & 1.83 \\
  & E7M0           & 253 & $-1.95$           & 2.05 \\
\bottomrule
\end{tabular}
\end{table}

Several patterns emerge from Table~\ref{tab:shortlist}.

\paragraph{E2M$\boldsymbol{y}$ dominates every tier.}
At every element width, the format with 2 exponent bits
achieves the lowest distortion.  E2M1's logarithmic spacing
concentrates levels near the origin where the Gaussian
density peaks, while allocating a few outlier levels for
the tails---an efficient match to the source geometry.
This is consistent with the empirical finding
of van~Baalen et al.~\cite{vanbaalen2023fp8int8} that
FP8-E2 minimizes scalar MSE for Gaussian inputs.
Our rate-distortion analysis confirms and extends this
observation to all element widths and rates via
Blahut-Arimoto.
Formats with $x \geq 4$ exponent bits perform poorly:
their extreme dynamic range places most levels far from
the Gaussian bulk, and the encoder must pay a large
KL tax to avoid these useless levels.

\paragraph{E2M1 is optimal among 4-bit formats at $R = 1, 2, 3$.}
The optimality of E2M1 among 4-bit formats is not specific
to $R = 2$.  At $R = 1$, the 4-bit $\log_2 D_{\infty}$
values are $-1.99$ (E2M1), $-1.94$ (E1M2), $-1.86$ (E3M0);
at $R = 3$, they are $-5.55$ (E2M1), $-5.31$ (E1M2),
$-4.51$ (E3M0).
E2M1 achieves the lowest distortion at
every tested rate $R \in \{1, 2, 3\}$.

\paragraph{Diminishing returns beyond 4-bit elements
at sub-4-bit encoding rates.}
At rates $R \approx 2$ bits per
element---the regime most relevant to our work---the
gap between the best 4-bit format (E2M1, $-3.87$) and the
best 5-bit format (E2M2, $-3.90$) for random codebooks is only $0.03$ in
$\log_2 D$.  Going from 5-bit to 8-bit yields
\emph{no further improvement}: $\log_2 D_{\infty}$
saturates at $-3.90$ for E2M2, E2M3, E2M4, and E2M5
($K = 253$) alike.
This is \emph{not} a claim that 8-bit and 4-bit elements
are equivalent in general; at higher rates ($R > 4$), the
larger alphabet would prevail.  But in the sub-4-bit
encoding regime, the additional mantissa bits refine the
level grid in regions that are already well-covered.

\begin{remark}[Converse for random codebooks]
\label{rmk:optimality}
The values in Table~\ref{tab:shortlist} are the
asymptotic NMSE limits of random codebooks whose elements
are drawn i.i.d.\ from~$q$ (uniform over raw indices).
No such random codebook can achieve
$\log_2(\text{NMSE}) < -3.87$ with E2M1 elements at
2 bits per element, regardless of dimension.
This is both a converse and an achievability result
(as $d \to \infty$).
Optimizing the codebook generation distribution yields
the tighter bound $D^*_{\mathcal{A}}(R)$
(Remark~\ref{rmk:fp8_dead_zone}).
\end{remark}

\begin{remark}[Early saturation of element width]
\label{rmk:saturation}
At rate $R = 2$ bits per element, the type-optimized
distortion saturates at $\log_2 D_{\infty} \approx
-3.90$ once the element width reaches 5 bits (E2M2, $K =
31$).  Increasing to 6-bit ($K = 63$), 7-bit ($K = 127$),
or even 8-bit ($K = 253$) yields no measurable benefit:
E2M5 achieves $-3.90$, a mere $0.03$ improvement over
4-bit E2M1.
This saturation is inherent: at rate $R$, the encoder
selects among $2^{dR}$ codewords, each a $d$-vector over
$\mathcal{A}$.  When $K \gg 2^R$ (here $K = 31$ vs.\
$2^2 = 4$), the bottleneck is the rate constraint itself,
not alphabet
resolution~\citep[Chapter~24]{polyanskiy2025infotheory}.
\end{remark}

\begin{remark}[The FP8 dead zone]
\label{rmk:fp8_dead_zone}
At low-to-moderate rates, the 8-bit tier provides
\emph{no meaningful distortion improvement} over 4-bit
E2M1 for random codebooks drawn from uniform raw indices:
\begin{center}
\begin{tabular}{@{}cccc@{}}
\toprule
$R$ & E2M1 & E2M5 & Gap \\
\midrule
1 & $-1.99$ & $-1.99$ & $0.004$ \\
2 & $-3.87$ & $-3.90$ & $0.03$ \\
3 & $-5.55$ & $-5.77$ & $0.21$ \\
\bottomrule
\end{tabular}
\end{center}
\noindent
The ``FP8 dead zone'' persists at $R \leq 2$ even though
the encoder is free to exploit atypical codewords (whose
element distribution deviates from~$q$): the KL penalty
for such deviations consumes rate that would otherwise
reduce distortion.
The additional 238 levels of an 8-bit alphabet are
wasted when the rate constraint limits the encoder to
$2^{dR}$ codewords regardless of alphabet size
(Remark~\ref{rmk:saturation}).
At $R = 3$ the gap opens to $0.21$: the 4-bit alphabet's
$K = 15$ levels begin to limit resolution.
We verify this by solving the \emph{unconstrained}
Blahut-Arimoto problem (optimizing~$q$ jointly with the
test channel).
At $R = 2$, E2M1 reaches
$\log_2 D^*_{\mathcal{A}} = -3.99$ and E2M5 reaches $-4.00$,
both essentially at the Shannon bound.
The dead zone is therefore the price of
\emph{uniform-index codebook generation}: with an
optimized generation distribution, both formats reach
Shannon, but this would sacrifice the $O(1)$-per-element
decoding that makes random codebooks practical in SW
(Section~\ref{sec:kernels}).
\end{remark}

\begin{figure}[t]
\centering
\includegraphics[width=\linewidth]{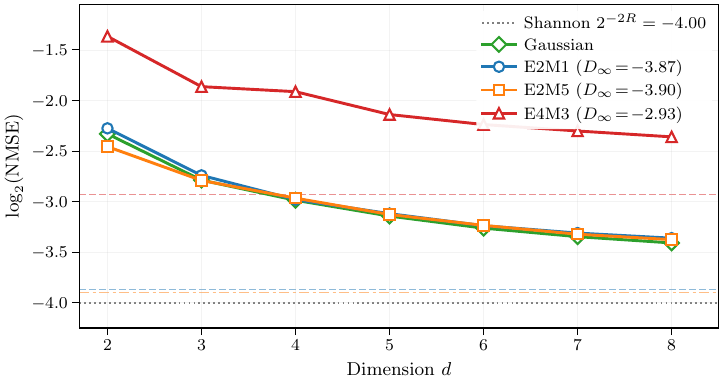}
\caption{Random codebook NMSE vs.\ dimension $d$ at rate
$R = 2$ bits/element.  Dashed lines show $D_\infty$
bounds from Table~\ref{tab:shortlist}; the dotted line
is the Shannon bound $D^*(R) = 2^{-2R}$.
A Gaussian (FP32) codebook converges to Shannon but
offers no practical advantage over E2M1 or E2M5,
confirming that the finite alphabet costs almost nothing
at this rate.
E2M1 and E2M5 are indistinguishable (FP8 dead zone,
Remark~\ref{rmk:fp8_dead_zone}).  E4M3 converges to a
much worse limit; convergence is slow because the
optimal codeword type deviates strongly from~$q$.}
\label{fig:convergence}
\end{figure}

\paragraph{Convergence with dimension.}
Figure~\ref{fig:convergence} plots the empirical NMSE of
random i.i.d.\ codebooks as a function of codebook
dimension~$d$ at rate $R = 2$ for three finite-alphabet
formats---E2M1 (4-bit), E2M5 (best 8-bit), and E4M3
(OCP FP8)---alongside a Gaussian (FP32) codebook whose
elements are drawn i.i.d.\ from $\mathcal{N}(0,1)$.
The Gaussian curve converges to the Shannon bound
$D^*(R) = 2^{-2R}$, yet is virtually indistinguishable
from E2M1 and E2M5 at every dimension tested: the
finite alphabet costs almost nothing at $R = 2$.
Both E2M1 and E2M5 converge rapidly toward their
respective $D_\infty$ bounds ($-3.87$ and $-3.90$), as
guaranteed by the type-optimized
R-D theorem~\eqref{eqn:type_opt_rd}, and are themselves
nearly indistinguishable---confirming the FP8 dead zone
at practical codebook sizes, not just in the asymptotic
limit.
E4M3, despite having the same $K = 253$ levels, converges
much more slowly: its $D_\infty = -2.93$ is far worse
due to the large KL tax the encoder pays to avoid the
At the moderate dimensions in the figure, E4M3 has not
yet reached its asymptotic limit, since the optimal
codeword type deviates strongly from~$q$ and requires
exponentially many codewords (large~$d$) to populate.
The uneven rate of descent at small~$d$ (e.g., $d = 3 \to 4$)
reflects codebook-to-codebook fluctuation: with only
$2^{Rd}$ codewords in a $K^d$-element space, the realized
codebook quality varies significantly across random seeds.

\paragraph{Interpretation.}
To our knowledge, the finite-alphabet R-D analysis provides
the first systematic rate-distortion comparison of hardware
floating-point formats for sub-4-bit vector quantization.
Prior VQ methods choose output formats
heuristically~\cite{chee2024quip,aqlm,
van2024gptvq}; Table~\ref{tab:shortlist} and the
rate sweep above show
that E2M1 is information-theoretically optimal among 4-bit
formats at every rate $R \in \{1, 2, 3\}$.
At $R \leq 2$, wider elements (5--8 bit) close at most
$0.015$ additional bits of the gap to Shannon
($0.03$ in $\log_2 D$) for random codebooks from uniform
raw indices; at $R = 3$ the gap grows to $0.11$ bits
($0.21$ in $\log_2 D$) as the 4-bit alphabet's $K = 15$
levels begin to limit resolution
(Remark~\ref{rmk:fp8_dead_zone}).
Unconstrained Blahut-Arimoto optimization confirms this
gap is the price of uniform-index codebook generation: with
an optimized generation distribution, all formats with
$\geq 1$ mantissa bit reach the Shannon bound
at $R = 2$ (Remark~\ref{rmk:fp8_dead_zone}).
Combined with Blackwell's native FP4 tensor core support,
this makes E2M1 the unique format that is simultaneously
optimal in distortion \emph{and} hardware throughput.

\subsection{From Theory to Practice}
\label{sec:connection_practice}

The preceding analysis makes three predictions:
\begin{enumerate}
\item E2M1 is the optimal 4-bit element format at rates
  $R = 1$--$3$ (Table~\ref{tab:shortlist}).
\item Wider elements (5--8 bit) offer negligible improvement
  (Remark~\ref{rmk:saturation}).
\item A random codebook suffices
  (Theorems~\ref{thm:random_codebook}--\ref{thm:doubling}).
\end{enumerate}
E2M1 maps directly to Blackwell's NVFP4 format, the native
input type for the FP4 tensor core GEMM instruction.
The information-theoretically optimal format is therefore
also the format with the highest hardware throughput---no
format conversion overhead at inference time.
PRQ exploits this alignment: E2M1 codewords are
generated by a single 32-bit LCG at rate $R = 2$, and the
fused dequantize-GEMM kernel
(Section~\ref{sec:kernels}) decodes them directly into
the tensor core pipeline at line rate.

\subsection{Gaussian assumption validation.}
\label{sec:experiments}
The analysis above models weight vectors as
$w \sim \mathcal{N}(0, I_d)$.  While LLM weight
distributions are not exactly Gaussian, what matters for
format selection is not the distributional assumption per se,
but whether the \emph{format ranking} it predicts transfers
to real weights.
We verify this on DeepSeek~R1
weights~\cite{deepseekai2025deepseekr1}, testing both
\emph{shared} experts (active on every token) and
\emph{routed} experts (sparsely activated).
For each of the three distinct 4-bit and three distinct 8-bit
ExMy formats, we draw a random codebook
($d = 4$, $R = 2$, $M = 2^{Rd} = 256$) and block-scale-quantize
\texttt{down\_proj} matrices
(block size~128, 255 scale steps for FP8 sweep)
across 8 evenly spaced layers (layers 3, 11, 19, \ldots, 59),
with 4 routed experts per layer.
For shared experts we additionally test the fused
\texttt{gate\_up\_proj} projection.
To control for codebook randomness, we repeat with three
independent seeds and report mean~$\pm$~std of
$\log_2\,\text{NMSE}$ (lower is better).
The measured ranking matches the Gaussian-theory prediction
from Table~\ref{tab:shortlist} in all cases---across both
expert types, projection types, and both element widths.
Within each element width, the format with the lowest
$D_\infty$ achieves the lowest empirical NMSE:
\begin{center}
\begin{tabular}{@{}l c c c c@{}}
\toprule
\multicolumn{5}{c}{\textit{4-bit entry formats (within-width ranking) at dim $d=4$, bitrate $R=2$ for PRQ}} \\
\cmidrule(lr){1-5}
Format & $D_\infty$ & Shared \texttt{down} & Shared \texttt{gate\_up} & Routed \texttt{down} \\
\midrule
E2M1 & $-3.87$ & $-2.85 \pm 0.01$ & $-2.84 \pm 0.00$ & $-2.95 \pm 0.01$ \\
E1M2\,/\,E0M3 & $-3.67$ & $-2.64 \pm 0.01$ & $-2.72 \pm 0.01$ & $-2.93 \pm 0.01$ \\
E3M0 & $-3.38$ & $-2.53 \pm 0.03$ & $-2.49 \pm 0.03$ & $-2.48 \pm 0.03$ \\
\midrule
\multicolumn{5}{c}{\textit{8-bit entry formats (within-width ranking) at dim $d=4$, bitrate $R=2$ for PRQ}} \\
\cmidrule(lr){1-5}
Format & $D_\infty$ & Shared \texttt{down} & Shared \texttt{gate\_up} & Routed \texttt{down} \\
\midrule
E2M5 & $-3.90$ & $-2.83 \pm 0.02$ & $-2.83 \pm 0.02$ & $-2.96 \pm 0.02$ \\
E1M6\,/\,E0M7 & $-3.64$ & $-2.61 \pm 0.01$ & $-2.70 \pm 0.01$ & $-2.92 \pm 0.01$ \\
E3M4 & $-3.49$ & $-2.45 \pm 0.04$ & $-2.45 \pm 0.04$ & $-2.39 \pm 0.04$ \\
\bottomrule
\end{tabular}
\end{center}
The ranking is consistent across expert types: routed
experts, despite their sparser activation patterns, exhibit
the same format ordering as shared experts.
Note that the best 8-bit format (E2M5) offers no
improvement over the best 4-bit format (E2M1) in any
setting, consistent with the FP8 dead-zone effect
(Remark~\ref{rmk:fp8_dead_zone}).

\subsection{Geometric structure of our low-precision pseudorandom codebooks}
\begin{figure*}[t] % use figure instead of figure* for single-column docs
    \centering
    \begin{subfigure}{0.32\textwidth}
        \centering
        \includegraphics[width=\linewidth]{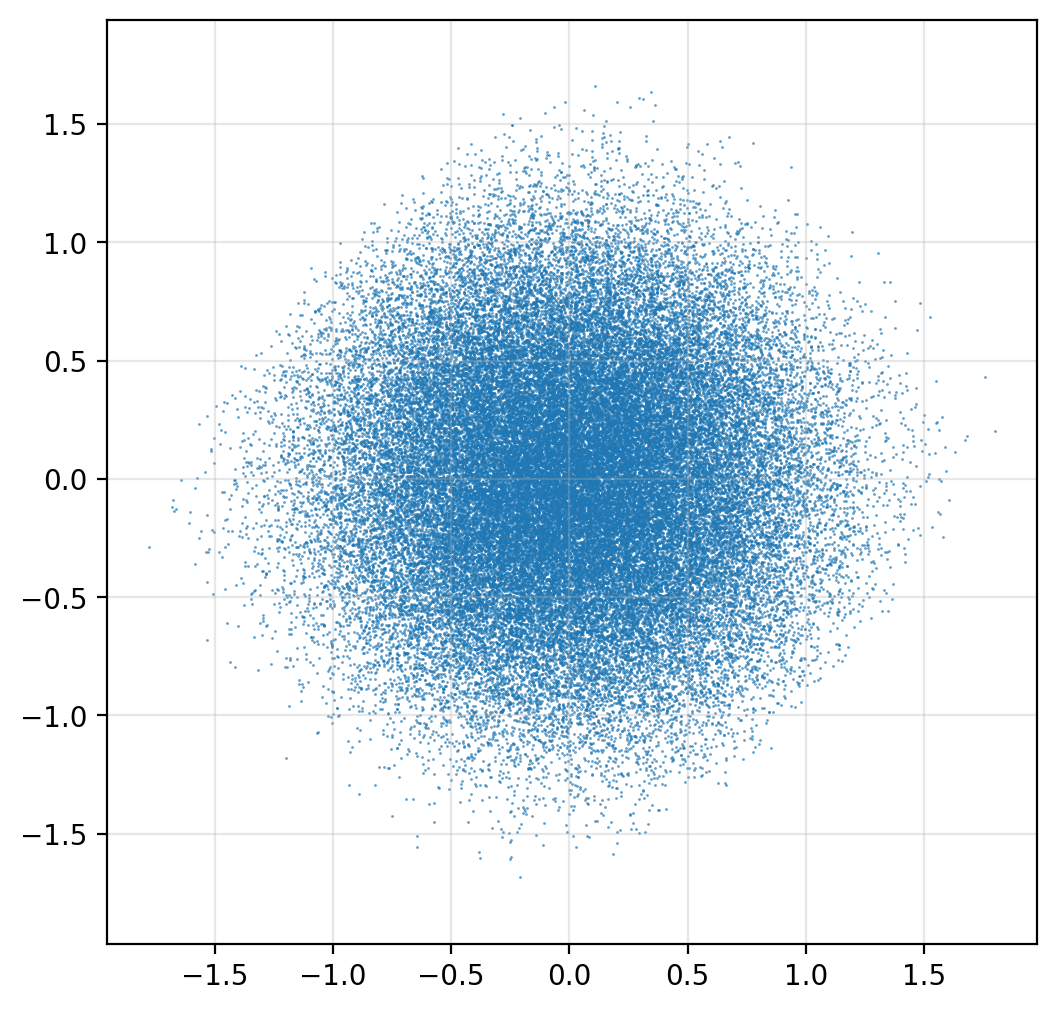}
        \caption{Unquantized Kmeans Codebook}
    \end{subfigure}
    \hfill
    \begin{subfigure}{0.32\textwidth}
        \centering
        \includegraphics[width=\linewidth]{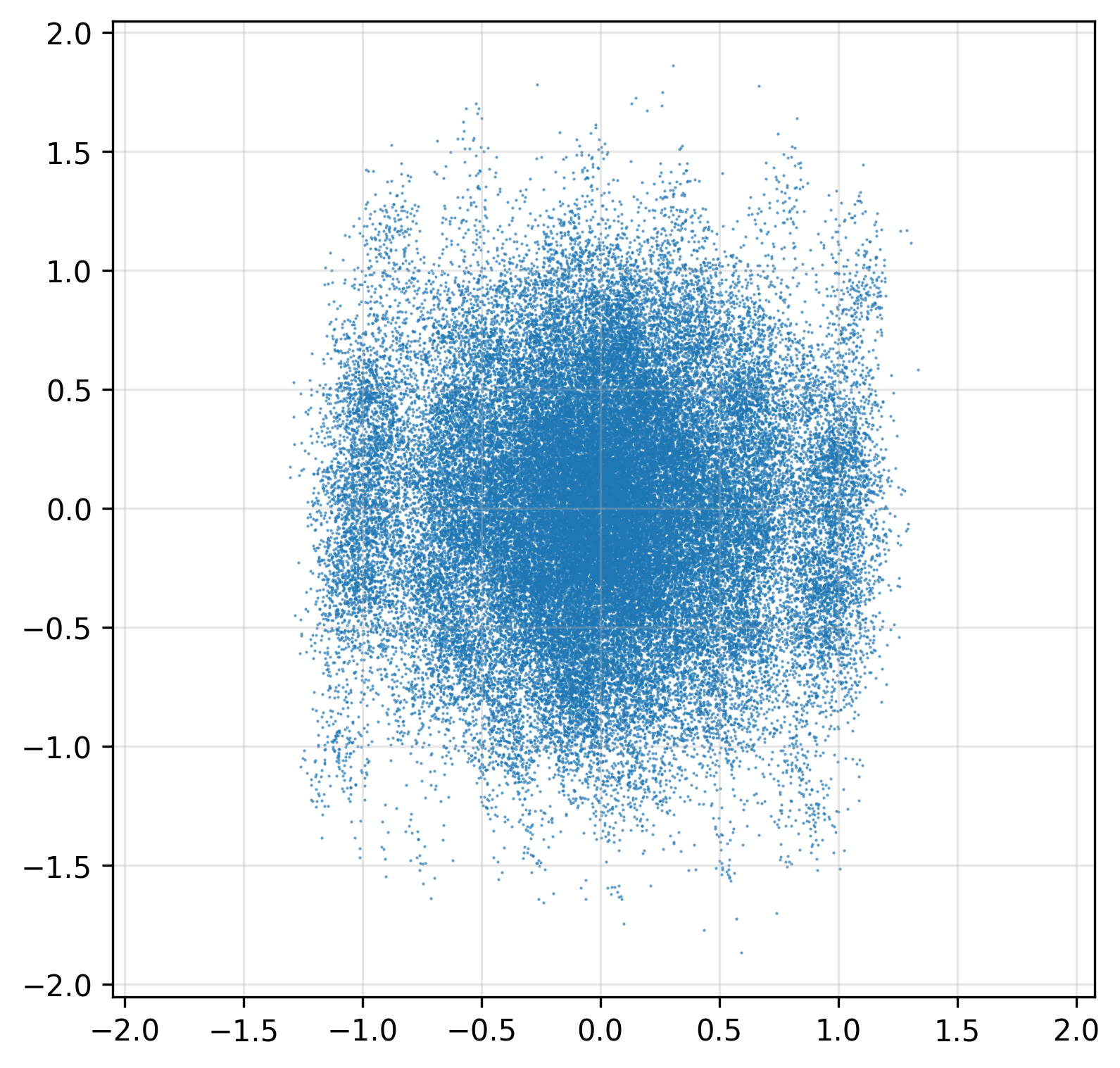}
        \caption{Psuedorandom FP4 Codebook}
    \end{subfigure}
    \hfill
    \begin{subfigure}{0.32\textwidth}
        \centering
        \includegraphics[width=\linewidth]{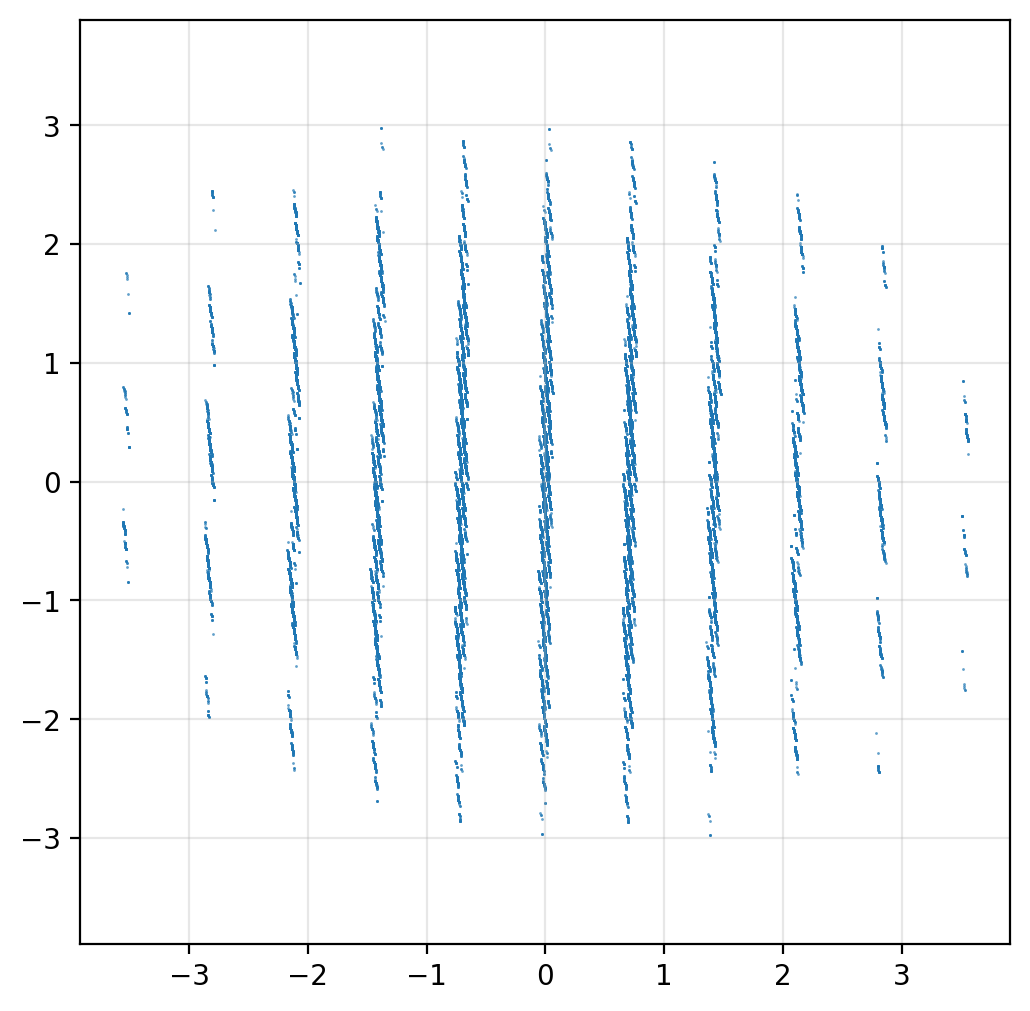}
        \caption{E8P Codebook}
    \end{subfigure}

    \caption{Structure of randomly generated low-precision codebooks compared with unquantized calibrated codebooks learned by high-dimensional Lloyd-Max quantization on sampled weights, and with the E8P lattice codebook from QuIP\# ~\cite{tseng2024quip}. All codebooks are visualized using PCA.}
    \label{fig:codebooks_structure}
\end{figure*}

Figure \ref{fig:codebooks_structure} compares the geometric structure of different vector quantization codebooks after projection into two dimensions using PCA. The unquantized calibrated codebook learned through high-dimensional Lloyd-Max clustering exhibits a dense and approximately isotropic distribution, reflecting adaptation to the underlying weight distribution. The proposed pseudorandom FP4 codebook produces a similarly uniform and isotropic structure despite being generated implicitly from pseudo-random seeds rather than learned centroids, suggesting that random low-precision codebooks can approximate the coverage properties of calibrated vector quantizers. In contrast, the E8P lattice codebook from QuIP\# exhibits a highly structured and discretized geometry with strong axis-aligned regularity. These results highlight that pseudorandom implicit codebooks preserve the high-dimensional coverage characteristics of learned codebooks while avoiding explicit storage and complex lattice decoding.

\subsection{Hierarchical search rate distortion}
\label{sec:hierarchical_search_appendix}
The hierarchical search achieves reconstruction quality nearly identical to exhaustive search while substantially reducing the number of evaluated entries. Increasing the number of probes consistently improves NMSE, although gains become marginal beyond 4 probes. Using 64 or 128 clusters is sufficient to recover near-exhaustive performance while searching only a small fraction of the LUT. For example, with 128 clusters and 8 probes, the method achieves -3.34 $\log_2(\text{NMSE})$ compared to the exhaustive-search baseline of -3.35 while evaluating only 4,224 entries. This demonstrates that the proposed hierarchical search preserves rate--distortion performance with significant search reduction. In KV-cache evaluations, we use 64 clusters with exhaustive Top-4 cluster search, reducing the search space from 64K to approximately 4K entries with negligible impact on reconstruction quality.

\begin{table}[H]
\centering
\caption{Effect of number of clusters and probes on search complexity and reconstruction error for the hierarchical codebook search at 2 bits.}
\label{tab:cluster_probe_ablation}
\begin{tabular}{c c c c}
\toprule
\textbf{\#Clusters} & \textbf{Top-K Clusters} & \textbf{Total \#Entries Searched} & \textbf{$\log_2(\text{NMSE})$} \\
\midrule
1 (exhaustive) & 1 & 65536 & -3.35 \\
\midrule
16  & 1 & 4112  & -2.50 \\
16  & 2 & 8208  & -3.29 \\
16  & 4 & 16400 & -3.34 \\
16  & 8 & 32784 & -3.35 \\
\midrule
32  & 1 & 2080  & -2.52 \\
32  & 2 & 4128  & -3.23 \\
32  & 4 & 8224  & -3.33 \\
32  & 8 & 16416 & -3.35 \\
\midrule
64  & 1 & 1088  & -2.70 \\
64  & 2 & 2112  & -3.23 \\
64  & 4 & 4160  & -3.32 \\
64  & 8 & 8256  & -3.35 \\
\midrule
128 & 1 & 640   & -2.73 \\
128 & 2 & 1152  & -3.16 \\
128 & 4 & 2176  & -3.28 \\
128 & 8 & 4224  & -3.34 \\
\bottomrule
\end{tabular}
\end{table}

\section{Accuracy Evaluations}
\label{appendix:accuracy}
\subsection{PTQ Setup}
\label{app:ptq_setup}
For all PTQ evaluations, we use pretrained models downloaded from Hugging Face and quantize them using the open-source ModelOpt framework. For our vector formats, we implement custom quantization plugins that first apply abs-max block scaling, then partition each block into one or more vectors.
\subsection{Evals Details}
\label{app:evals_details}
We evaluate PRQ across a diverse set of benchmarks covering knowledge, reasoning, code generation,
agentic tool use, instruction following, scientific programming and software engineering. Knowledge
and reasoning ability are evaluated using MMLU-Pro~\cite{mmlu} and GPQA
Diamond~\cite{rein2023gpqa}. Code generation is evaluated on
LiveCodeBench~v6~\cite{jain2024livecodebench}, and multi-turn agentic tool use on
Tau2~\cite{barres2025tau}. Instruction-following quality is assessed using
IFBench~\cite{pyatkin2025generalizing}, and scientific programming ability on
SciCode~\cite{tian2024scicode}. For Nemotron~3.5 Super we additionally report SWE-bench
Verified~\cite{jimenez2024swe}. Several benchmarks are averaged over repeated runs: GPQA,
Tau2, IFBench and SciCode over 8 repeats and LiveCodeBench over 3; MMLU-Pro and SWE-bench Verified
are single runs. Table~\ref{tab:benchmark_details} summarizes the evaluation setup and reported
metrics. A run that could not finish, because the quantized model no longer terminated its
reasoning on some questions, is scored with its unanswered questions counted as wrong. All
benchmarks were run with the open-source NVIDIA NeMo Evaluator~\cite{nemoevaluator2025}.

\begin{table}[H]
\centering
\caption{Evaluation benchmarks and reported metrics used throughout the paper.}
\label{tab:benchmark_details}
\begin{tabular}{l l l c}
\toprule
Benchmark & Category & Metric & Repeats \\
\midrule
MMLU-Pro~\cite{mmlu} & Knowledge & Accuracy & 1 \\
GPQA Diamond~\cite{rein2023gpqa} & Reasoning & Accuracy, Avg@8 & 8 \\
LiveCodeBench v6~\cite{jain2024livecodebench} & Code Generation & Pass@1, Avg@3 & 3 \\
Tau2~\cite{barres2025tau} & Agentic Tool Use & Mean Reward, Avg@8 & 8 \\
IFBench~\cite{pyatkin2025generalizing} & Instruction Following & Mean Reward, Avg@8 & 8 \\
SciCode~\cite{tian2024scicode} & Scientific Coding & Sub-task Acc., Avg@8 & 8 \\
SWE-bench Verified~\cite{jimenez2024swe} & Software Engineering & Resolved Rate & 1 \\
\bottomrule
\end{tabular}
\end{table}

\subsection{Detailed Weight PTQ Results}
\label{app:extra_ptq_weights}
The main paper reports per-benchmark results for Nemotron~3.5 Super
(Table~\ref{tab:detail-nemotron35-super-main}). Tables~\ref{tab:detail-nemotron35-nano},
\ref{tab:detail-gemma-4-26b-a4b}, \ref{tab:detail-qwen38-flash-next},
\ref{tab:detail-qwen38-27b} and~\ref{tab:detail-deepseek-v4-flash} give the same comparison for
the other five models. All results use one scale per 128 weights and quantize weights only.

\begin{table}[H]
\centering
\setlength{\tabcolsep}{3.5pt}
\caption{Per-benchmark results for Nemotron 3.5 Lightning. }
\label{tab:detail-nemotron35-nano}
\begin{tabular}{llccccccc}
\toprule
Bits & Method & MMLU-Pro & GPQA & LCB & Tau2 & SciCode & IFBench & Mean \\
\midrule
16 & Baseline & 82.2{\scriptsize$\pm$0.3} & 76.6{\scriptsize$\pm$1.1} & 80.7{\scriptsize$\pm$0.6} & 64.5{\scriptsize$\pm$2.1} & 34.7{\scriptsize$\pm$2.2} & 72.9{\scriptsize$\pm$1.9} & 68.6{\scriptsize$\pm$0.6} \\
\midrule
4.5 & NVFP4 & 81.8{\scriptsize$\pm$0.4} & 76.4{\scriptsize$\pm$2.1} & 80.4{\scriptsize$\pm$1.5} & 64.5{\scriptsize$\pm$1.7} & 35.2{\scriptsize$\pm$2.1} & 74.1{\scriptsize$\pm$2.3} & 68.7{\scriptsize$\pm$0.7} \\
\midrule
3.06 & HIGGS & 80.8{\scriptsize$\pm$0.4} & 73.8{\scriptsize$\pm$2.0} & \textbf{78.8{\scriptsize\boldmath$\pm$0.8}} & \textbf{66.1{\scriptsize\boldmath$\pm$2.8}} & \textbf{33.9{\scriptsize\boldmath$\pm$1.1}} & 74.8{\scriptsize$\pm$1.1} & 68.0{\scriptsize$\pm$0.6} \\
3.06 & IQ3\_XXS & 80.6{\scriptsize$\pm$0.4} & 74.2{\scriptsize$\pm$1.5} & 77.5{\scriptsize$\pm$1.3} & 65.3{\scriptsize$\pm$2.8} & 31.7{\scriptsize$\pm$2.8} & 72.2{\scriptsize$\pm$1.5} & 66.9{\scriptsize$\pm$0.8} \\
3.06 & K-means & \textbf{81.6{\scriptsize\boldmath$\pm$0.4}} & \textbf{75.6{\scriptsize\boldmath$\pm$2.2}} & 78.1{\scriptsize$\pm$0.5} & 64.6{\scriptsize$\pm$1.8} & 32.3{\scriptsize$\pm$4.3} & 73.1{\scriptsize$\pm$1.9} & 67.6{\scriptsize$\pm$0.9} \\
3.06 & \textbf{PRQ (ours)} & 81.4{\scriptsize$\pm$0.4} & 74.9{\scriptsize$\pm$2.0} & 78.6{\scriptsize$\pm$1.1} & 65.6{\scriptsize$\pm$1.7} & 33.0{\scriptsize$\pm$1.7} & \textbf{75.0{\scriptsize\boldmath$\pm$2.0}} & \textbf{68.1{\scriptsize\boldmath$\pm$0.6}} \\
\midrule
2.06 & E8P & 78.1{\scriptsize$\pm$0.4} & 67.7{\scriptsize$\pm$1.5} & 70.3{\scriptsize$\pm$0.4} & 65.8{\scriptsize$\pm$2.2} & \textbf{32.2{\scriptsize\boldmath$\pm$1.2}} & 71.2{\scriptsize$\pm$1.5} & 64.2{\scriptsize$\pm$0.5} \\
2.06 & HIGGS & 78.3{\scriptsize$\pm$0.4} & 69.0{\scriptsize$\pm$2.2} & 69.8{\scriptsize$\pm$0.5} & \textbf{66.7{\scriptsize\boldmath$\pm$2.4}} & 31.5{\scriptsize$\pm$2.4} & \textbf{72.9{\scriptsize\boldmath$\pm$1.6}} & 64.7{\scriptsize$\pm$0.7} \\
2.06 & K-means & \textbf{78.8{\scriptsize\boldmath$\pm$0.4}} & \textbf{70.5{\scriptsize\boldmath$\pm$2.4}} & \textbf{73.3{\scriptsize\boldmath$\pm$1.5}} & 63.7{\scriptsize$\pm$2.5} & 31.0{\scriptsize$\pm$2.1} & 72.5{\scriptsize$\pm$1.8} & \textbf{65.0{\scriptsize\boldmath$\pm$0.8}} \\
2.06 & IQ2\_XXS & 76.3{\scriptsize$\pm$0.4} & 58.5{\scriptsize$\pm$2.6} & 65.3{\scriptsize$\pm$1.2} & 64.0{\scriptsize$\pm$3.5} & 29.7{\scriptsize$\pm$2.2} & 67.2{\scriptsize$\pm$1.4} & 60.2{\scriptsize$\pm$0.9} \\
2.06 & \textbf{PRQ (ours)} & 78.6{\scriptsize$\pm$0.4} & 68.6{\scriptsize$\pm$1.3} & 72.0{\scriptsize$\pm$1.2} & 63.5{\scriptsize$\pm$2.8} & 30.7{\scriptsize$\pm$2.2} & 70.0{\scriptsize$\pm$1.8} & 63.9{\scriptsize$\pm$0.7} \\
\bottomrule
\end{tabular}
\end{table}

\begin{table}[H]
\centering
\setlength{\tabcolsep}{3.5pt}
\caption{Per-benchmark results for Gemma 4 26B.}
\label{tab:detail-gemma-4-26b-a4b}
\begin{tabular}{llccccccc}
\toprule
Bits & Method & MMLU-Pro & GPQA & LCB & Tau2 & SciCode & IFBench & Mean \\
\midrule
16 & Baseline & 85.3{\scriptsize$\pm$0.3} & 81.4{\scriptsize$\pm$1.7} & 81.2{\scriptsize$\pm$0.6} & 61.5{\scriptsize$\pm$2.0} & 40.0{\scriptsize$\pm$1.7} & 77.4{\scriptsize$\pm$1.1} & 71.1{\scriptsize$\pm$0.6} \\
\midrule
4.5 & NVFP4 & 85.0{\scriptsize$\pm$0.3} & 78.7{\scriptsize$\pm$2.5} & 80.5{\scriptsize$\pm$1.7} & 60.7{\scriptsize$\pm$2.5} & 41.4{\scriptsize$\pm$1.7} & 77.8{\scriptsize$\pm$0.8} & 70.7{\scriptsize$\pm$0.7} \\
\midrule
3.06 & HIGGS & 84.1{\scriptsize$\pm$0.3} & \textbf{80.2{\scriptsize\boldmath$\pm$1.0}} & \textbf{82.2{\scriptsize\boldmath$\pm$0.6}} & 61.4{\scriptsize$\pm$2.0} & 39.6{\scriptsize$\pm$1.1} & 76.3{\scriptsize$\pm$2.1} & 70.6{\scriptsize$\pm$0.5} \\
3.06 & IQ3\_XXS & 84.2{\scriptsize$\pm$0.3} & 78.3{\scriptsize$\pm$1.1} & 81.6{\scriptsize$\pm$0.3} & \textbf{61.5{\scriptsize\boldmath$\pm$2.5}} & 41.5{\scriptsize$\pm$1.6} & \textbf{76.8{\scriptsize\boldmath$\pm$1.0}} & \textbf{70.7{\scriptsize\boldmath$\pm$0.6}} \\
3.06 & K-means & \textbf{84.4{\scriptsize\boldmath$\pm$0.3}} & 79.3{\scriptsize$\pm$2.2} & 81.8{\scriptsize$\pm$0.6} & 55.4{\scriptsize$\pm$1.7} & 41.1{\scriptsize$\pm$2.3} & 76.0{\scriptsize$\pm$1.6} & 69.7{\scriptsize$\pm$0.7} \\
3.06 & \textbf{PRQ (ours)} & 84.1{\scriptsize$\pm$0.3} & 79.2{\scriptsize$\pm$1.4} & 80.2{\scriptsize$\pm$0.8} & 61.0{\scriptsize$\pm$1.9} & \textbf{42.4{\scriptsize\boldmath$\pm$1.8}} & 76.8{\scriptsize$\pm$1.2} & 70.6{\scriptsize$\pm$0.6} \\
\midrule
2.06 & E8P & 81.2{\scriptsize$\pm$0.4} & 73.1{\scriptsize$\pm$2.5} & 72.5{\scriptsize$\pm$1.0} & 57.1{\scriptsize$\pm$2.6} & 36.8{\scriptsize$\pm$1.7} & 75.6{\scriptsize$\pm$1.9} & 66.1{\scriptsize$\pm$0.8} \\
2.06 & HIGGS & 81.2{\scriptsize$\pm$0.4} & 71.7{\scriptsize$\pm$2.3} & 75.0{\scriptsize$\pm$0.7} & 57.3{\scriptsize$\pm$2.1} & 36.9{\scriptsize$\pm$0.9} & 75.9{\scriptsize$\pm$1.5} & 66.3{\scriptsize$\pm$0.6} \\
2.06 & K-means & \textbf{81.4{\scriptsize\boldmath$\pm$0.4}} & 71.8{\scriptsize$\pm$1.3} & 74.6{\scriptsize$\pm$1.7} & 56.3{\scriptsize$\pm$1.7} & 35.8{\scriptsize$\pm$1.6} & 75.3{\scriptsize$\pm$1.3} & 65.9{\scriptsize$\pm$0.6} \\
2.06 & IQ2\_XXS & 80.6{\scriptsize$\pm$0.4} & \textbf{73.7{\scriptsize\boldmath$\pm$1.7}} & \textbf{77.1{\scriptsize\boldmath$\pm$0.6}} & 52.5{\scriptsize$\pm$1.2} & \textbf{40.1{\scriptsize\boldmath$\pm$2.5}} & \textbf{76.6{\scriptsize\boldmath$\pm$1.3}} & \textbf{66.7{\scriptsize\boldmath$\pm$0.6}} \\
2.06 & \textbf{PRQ (ours)} & 81.2{\scriptsize$\pm$0.4} & 72.2{\scriptsize$\pm$1.6} & 74.0{\scriptsize$\pm$2.6} & \textbf{61.1{\scriptsize\boldmath$\pm$1.7}} & 37.4{\scriptsize$\pm$1.8} & 74.4{\scriptsize$\pm$1.1} & 66.7{\scriptsize$\pm$0.7} \\
\bottomrule
\end{tabular}
\end{table}

\begin{table}[H]
\centering

\setlength{\tabcolsep}{3.5pt}
\caption{Per-benchmark results for Qwen Flash-Next. }
\label{tab:detail-qwen38-flash-next}
\begin{tabular}{llccccccc}
\toprule
Bits & Method & MMLU-Pro & GPQA & LCB & Tau2 & SciCode & IFBench & Mean \\
\midrule
16 & Baseline & 88.1{\scriptsize$\pm$0.3} & 92.7{\scriptsize$\pm$0.5} & 94.3{\scriptsize$\pm$0.3} & 81.3{\scriptsize$\pm$2.1} & 46.7{\scriptsize$\pm$2.1} & 75.5{\scriptsize$\pm$1.1} & 79.8{\scriptsize$\pm$0.5} \\
\midrule
4.5 & NVFP4 & 88.1{\scriptsize$\pm$0.3} & 92.6{\scriptsize$\pm$1.8} & 94.6{\scriptsize$\pm$0.8} & 81.9{\scriptsize$\pm$2.9} & 46.3{\scriptsize$\pm$2.2} & 75.3{\scriptsize$\pm$1.1} & 79.8{\scriptsize$\pm$0.7} \\
\midrule
3.06 & HIGGS & 87.4{\scriptsize$\pm$0.3} & \textbf{92.4{\scriptsize\boldmath$\pm$1.1}} & 94.2{\scriptsize$\pm$0.8} & \textbf{83.0{\scriptsize\boldmath$\pm$1.4}} & 45.6{\scriptsize$\pm$2.5} & 76.6{\scriptsize$\pm$1.0} & 79.8{\scriptsize$\pm$0.6} \\
3.06 & IQ3\_XXS & 87.7{\scriptsize$\pm$0.3} & 91.4{\scriptsize$\pm$0.8} & 94.1{\scriptsize$\pm$0.6} & 82.2{\scriptsize$\pm$1.8} & 44.5{\scriptsize$\pm$2.6} & 76.4{\scriptsize$\pm$1.3} & 79.4{\scriptsize$\pm$0.6} \\
3.06 & K-means & \textbf{87.8{\scriptsize\boldmath$\pm$0.3}} & 91.7{\scriptsize$\pm$0.9} & \textbf{95.4{\scriptsize\boldmath$\pm$1.0}} & 82.3{\scriptsize$\pm$2.5} & \textbf{48.0{\scriptsize\boldmath$\pm$2.1}} & \textbf{76.6{\scriptsize\boldmath$\pm$1.2}} & \textbf{80.3{\scriptsize\boldmath$\pm$0.6}} \\
3.06 & \textbf{PRQ (ours)} & 87.2{\scriptsize$\pm$0.3} & 92.1{\scriptsize$\pm$0.7} & 94.4{\scriptsize$\pm$0.1} & 80.2{\scriptsize$\pm$2.5} & 46.3{\scriptsize$\pm$1.9} & 75.4{\scriptsize$\pm$1.4} & 79.3{\scriptsize$\pm$0.6} \\
\midrule
2.06 & E8P & 86.5{\scriptsize$\pm$0.3} & 89.3{\scriptsize$\pm$1.1} & 93.0{\scriptsize$\pm$0.7} & \textbf{80.0{\scriptsize\boldmath$\pm$2.0}} & 41.8{\scriptsize$\pm$1.7} & 76.3{\scriptsize$\pm$1.0} & 77.8{\scriptsize$\pm$0.5} \\
2.06 & HIGGS & 86.2{\scriptsize$\pm$0.3} & 90.6{\scriptsize$\pm$1.2} & 92.7{\scriptsize$\pm$0.4} & 77.5{\scriptsize$\pm$1.7} & 41.2{\scriptsize$\pm$1.3} & 76.4{\scriptsize$\pm$1.3} & 77.4{\scriptsize$\pm$0.5} \\
2.06 & K-means & 86.2{\scriptsize$\pm$0.3} & 89.9{\scriptsize$\pm$1.4} & 93.5{\scriptsize$\pm$0.9} & 76.6{\scriptsize$\pm$1.8} & 45.4{\scriptsize$\pm$2.2} & \textbf{76.6{\scriptsize\boldmath$\pm$1.4}} & 78.0{\scriptsize$\pm$0.6} \\
2.06 & IQ2\_XXS & 85.6{\scriptsize$\pm$0.3} & 87.9{\scriptsize$\pm$1.4} & 89.8{\scriptsize$\pm$0.5} & 71.9{\scriptsize$\pm$1.6} & 40.6{\scriptsize$\pm$2.5} & 73.2{\scriptsize$\pm$1.4} & 74.8{\scriptsize$\pm$0.6} \\
2.06 & \textbf{PRQ (ours)} & \textbf{86.7{\scriptsize\boldmath$\pm$0.3}} & \textbf{90.8{\scriptsize\boldmath$\pm$1.3}} & \textbf{93.8{\scriptsize\boldmath$\pm$0.4}} & 79.2{\scriptsize$\pm$2.3} & \textbf{46.1{\scriptsize\boldmath$\pm$1.4}} & 76.5{\scriptsize$\pm$1.2} & \textbf{78.9{\scriptsize\boldmath$\pm$0.5}} \\
\bottomrule
\end{tabular}
\end{table}

\begin{table}[H]
\centering

\setlength{\tabcolsep}{3.5pt}
\caption{Per-benchmark results for Qwen 27B. Entries marked as $t_{\text{out}}$ indicate runs that timed out due to severe accuracy degradation. $^\ast$: the run did not finish after 10$\times$ time; its unanswered questions are counted as wrong in the Mean.}
\label{tab:detail-qwen38-27b}
\begin{tabular}{llccccccc}
\toprule
Bits & Method & MMLU-Pro & GPQA & LCB & Tau2 & SciCode & IFBench & Mean \\
\midrule
16 & Baseline & 85.6{\scriptsize$\pm$0.3} & 90.0{\scriptsize$\pm$1.0} & 93.3{\scriptsize$\pm$1.1} & 77.2{\scriptsize$\pm$2.2} & 46.0{\scriptsize$\pm$1.5} & 74.9{\scriptsize$\pm$0.4} & 77.8{\scriptsize$\pm$0.5} \\
\midrule
4.5 & NVFP4 & 85.3{\scriptsize$\pm$0.3} & 90.4{\scriptsize$\pm$1.4} & 92.5{\scriptsize$\pm$0.0} & 78.2{\scriptsize$\pm$3.0} & 44.2{\scriptsize$\pm$2.2} & 74.4{\scriptsize$\pm$1.6} & 77.5{\scriptsize$\pm$0.7} \\
\midrule
3.06 & HIGGS & 84.2{\scriptsize$\pm$0.3} & 88.3{\scriptsize$\pm$0.6} & 90.4{\scriptsize$\pm$1.0} & 75.9{\scriptsize$\pm$2.5} & \textbf{45.1{\scriptsize\boldmath$\pm$3.0}} & 73.8{\scriptsize$\pm$1.0} & 76.3{\scriptsize$\pm$0.7} \\
3.06 & IQ3\_XXS & 84.1{\scriptsize$\pm$0.3} & 88.2{\scriptsize$\pm$1.9} & 84.0{\scriptsize$\pm$0.9} & 73.3{\scriptsize$\pm$1.2} & 39.8{\scriptsize$\pm$2.6} & 73.2{\scriptsize$\pm$1.3} & 73.8{\scriptsize$\pm$0.6} \\
3.06 & K-means & \textbf{84.9{\scriptsize\boldmath$\pm$0.3}} & 87.9{\scriptsize$\pm$1.3} & \textbf{93.0{\scriptsize\boldmath$\pm$0.4}} & 77.7{\scriptsize$\pm$2.0} & 44.4{\scriptsize$\pm$2.3} & 74.8{\scriptsize$\pm$1.0} & \textbf{77.1{\scriptsize\boldmath$\pm$0.6}} \\
3.06 & \textbf{PRQ (ours)} & 84.8{\scriptsize$\pm$0.3} & \textbf{89.5{\scriptsize\boldmath$\pm$1.5}} & 92.1{\scriptsize$\pm$1.6} & \textbf{78.1{\scriptsize\boldmath$\pm$1.6}} & 42.8{\scriptsize$\pm$2.1} & \textbf{75.3{\scriptsize\boldmath$\pm$1.1}} & 77.1{\scriptsize$\pm$0.6} \\
\midrule
2.06 & E8P & 80.8{\scriptsize$\pm$0.4} & 77.5{\scriptsize$\pm$2.1} & 67.0{\scriptsize$\pm$1.3} & \textbf{72.3{\scriptsize\boldmath$\pm$3.4}} & 28.1{\scriptsize$\pm$2.3} & \textbf{66.1{\scriptsize\boldmath$\pm$1.4}} & 65.3{\scriptsize$\pm$0.8} \\
2.06 & HIGGS & 76.7{\scriptsize$\pm$0.4} & 61.4{\scriptsize$\pm$2.9} & 64.2{\scriptsize$\pm$2.2} & 68.3{\scriptsize$\pm$2.2} & 28.0{\scriptsize$\pm$1.4} & 57.5{\scriptsize$\pm$1.5} & 59.4{\scriptsize$\pm$0.8} \\
2.06 & K-means & \textbf{81.0{\scriptsize\boldmath$\pm$0.4}} & \textbf{77.7{\scriptsize\boldmath$\pm$2.1}} & \textbf{85.2{\scriptsize\boldmath$\pm$0.7}} & 67.3{\scriptsize$\pm$1.8} & \textbf{39.4{\scriptsize\boldmath$\pm$1.9}} & 61.2{\scriptsize$\pm$1.3} & \textbf{68.6{\scriptsize\boldmath$\pm$0.6}} \\
2.06 & IQ2\_XXS & 66.0{\scriptsize$\pm$0.4} & 31.9{\scriptsize$\pm$1.3} & 13.4{\scriptsize$\pm$0.2} & 40.4{\scriptsize$\pm$1.8} & \text{out} & 27.0{\scriptsize$\pm$2.0} & 30.1{\scriptsize$\pm$0.7}$^\ast$ \\
2.06 & \textbf{PRQ (ours)} & 80.0{\scriptsize$\pm$0.4} & 76.8{\scriptsize$\pm$2.1} & 66.2{\scriptsize$\pm$1.7} & 70.7{\scriptsize$\pm$1.9} & 35.3{\scriptsize$\pm$1.9} & 57.7{\scriptsize$\pm$1.2} & 64.4{\scriptsize$\pm$0.7} \\
\bottomrule
\end{tabular}
\end{table}

\begin{table}[H]
\centering

\setlength{\tabcolsep}{3.5pt}
\caption{Per-benchmark results for DeepSeek V4 Flash. }
\label{tab:detail-deepseek-v4-flash}
\begin{tabular}{llcccccccc}
\toprule
Bits & Method & MMLU-Pro & GPQA & LCB & Tau2 & SciCode & IFBench & Mean & SWE-V \\
\midrule
16 & Baseline & 86.6{\scriptsize$\pm$0.3} & 87.5{\scriptsize$\pm$1.6} & 89.9{\scriptsize$\pm$1.2} & 85.7{\scriptsize$\pm$1.8} & 43.6{\scriptsize$\pm$2.5} & 82.2{\scriptsize$\pm$0.8} & 79.3{\scriptsize$\pm$0.6} & 70.2{\scriptsize$\pm$2.0} \\
\midrule
4.5 & NVFP4 & 86.4{\scriptsize$\pm$0.3} & 88.3{\scriptsize$\pm$1.4} & 89.6{\scriptsize$\pm$1.3} & 83.7{\scriptsize$\pm$2.0} & 42.2{\scriptsize$\pm$1.7} & 81.5{\scriptsize$\pm$1.4} & 78.6{\scriptsize$\pm$0.6} & 73.8{\scriptsize$\pm$2.0} \\
\midrule
3.06 & HIGGS & 86.2{\scriptsize$\pm$0.3} & \textbf{88.4{\scriptsize\boldmath$\pm$1.2}} & \textbf{90.0{\scriptsize\boldmath$\pm$0.6}} & \textbf{84.8{\scriptsize\boldmath$\pm$1.4}} & 44.5{\scriptsize$\pm$2.0} & 79.9{\scriptsize$\pm$1.0} & \textbf{79.0{\scriptsize\boldmath$\pm$0.5}} & \textbf{74.1{\scriptsize\boldmath$\pm$2.0}} \\
3.06 & IQ3\_XXS & \textbf{86.4{\scriptsize\boldmath$\pm$0.3}} & 87.9{\scriptsize$\pm$0.9} & 89.4{\scriptsize$\pm$0.7} & 83.8{\scriptsize$\pm$1.0} & \textbf{45.0{\scriptsize\boldmath$\pm$1.9}} & 79.9{\scriptsize$\pm$1.3} & 78.7{\scriptsize$\pm$0.5} & 72.4{\scriptsize$\pm$2.0} \\
3.06 & K-means & 86.3{\scriptsize$\pm$0.3} & 88.4{\scriptsize$\pm$1.7} & 89.1{\scriptsize$\pm$0.3} & 84.4{\scriptsize$\pm$2.1} & 42.2{\scriptsize$\pm$2.1} & 80.8{\scriptsize$\pm$1.0} & 78.5{\scriptsize$\pm$0.6} & 72.8{\scriptsize$\pm$2.0} \\
3.06 & \textbf{PRQ (ours)} & 86.1{\scriptsize$\pm$0.3} & 87.8{\scriptsize$\pm$0.8} & 89.3{\scriptsize$\pm$0.5} & 84.4{\scriptsize$\pm$1.3} & 43.3{\scriptsize$\pm$2.3} & \textbf{80.9{\scriptsize\boldmath$\pm$1.5}} & 78.6{\scriptsize$\pm$0.5} & 73.0{\scriptsize$\pm$2.0} \\
\midrule
2.06 & E8P & 83.6{\scriptsize$\pm$0.3} & 80.4{\scriptsize$\pm$1.5} & 71.7{\scriptsize$\pm$2.0} & 70.4{\scriptsize$\pm$2.3} & 38.7{\scriptsize$\pm$2.5} & 68.4{\scriptsize$\pm$3.0} & 68.9{\scriptsize$\pm$0.9} & 59.8{\scriptsize$\pm$2.2} \\
2.06 & HIGGS & 81.6{\scriptsize$\pm$0.4} & 74.4{\scriptsize$\pm$2.5} & 58.2{\scriptsize$\pm$1.1} & 20.2{\scriptsize$\pm$2.4} & 34.7{\scriptsize$\pm$2.6} & 61.1{\scriptsize$\pm$1.9} & 55.0{\scriptsize$\pm$0.8} & 10.8{\scriptsize$\pm$1.4} \\
2.06 & K-means & \textbf{85.5{\scriptsize\boldmath$\pm$0.3}} & \textbf{86.6{\scriptsize\boldmath$\pm$1.7}} & \textbf{88.0{\scriptsize\boldmath$\pm$0.9}} & \textbf{85.4{\scriptsize\boldmath$\pm$2.1}} & \textbf{44.2{\scriptsize\boldmath$\pm$2.2}} & \textbf{77.6{\scriptsize\boldmath$\pm$1.7}} & \textbf{77.9{\scriptsize\boldmath$\pm$0.7}} & \textbf{71.4{\scriptsize\boldmath$\pm$2.0}} \\
2.06 & IQ2\_XXS & 81.4{\scriptsize$\pm$0.4} & 70.3{\scriptsize$\pm$3.1} & 55.4{\scriptsize$\pm$1.8} & 35.2{\scriptsize$\pm$2.0} & 33.5{\scriptsize$\pm$1.7} & 58.7{\scriptsize$\pm$2.2} & 55.7{\scriptsize$\pm$0.8} & 7.4{\scriptsize$\pm$1.2} \\
2.06 & \textbf{PRQ (ours)} & 85.3{\scriptsize$\pm$0.3} & 85.5{\scriptsize$\pm$1.7} & 80.7{\scriptsize$\pm$2.8} & 82.8{\scriptsize$\pm$2.1} & 40.3{\scriptsize$\pm$2.8} & 73.5{\scriptsize$\pm$1.9} & 74.7{\scriptsize$\pm$0.9} & 71.3{\scriptsize$\pm$2.0} \\
\bottomrule
\end{tabular}
\end{table}

\begin{table}[H]
\centering
\caption{Weight PTQ results on Nemotron-3 Nano with microblock scaling (Block Size=16).}
\setlength{\tabcolsep}{1.2pt}
\renewcommand{\arraystretch}{1}

\begin{tabular}{l c c S S S S S S S S}
\toprule
 & & & \multicolumn{8}{c}{Accuracy (\%)} \\
\cmidrule(lr){4-11}
Method & Bits & Dim & {MMLU$\uparrow$} & {GPQA$\uparrow$} & {AIME$\uparrow$} & {LiveCode$\uparrow$} & {IF$\uparrow$} & {SciCode$\uparrow$} & {Ruler$\uparrow$} & {Average$\uparrow$} \\
\midrule

Baseline  & 16  & - & 54.07 & 75.51 & 35.00 & 68.50 & 64.42 & 31.66 & 95.18 & 60.62 \\
\midrule
NVFP4     & 4.5 & 1 & 53.82 & 75.51 & 35.00 & 67.99 & 65.12 & 32.45 & 95.02 & 60.70 \\
CLVQ (HIGGS) & 3.5 & 2  & 52.10 & 72.73 & 37.29 & 67.62 & 63.42 & 32.54 & 95.46 & 60.17 \\
% \midrule
PRQ (Ours) & 3.5 & 4  & \textbf{52.58} & 72.47 & 36.04 & \textbf{68.50} & \textbf{64.46} & 31.56 & 94.92 & 60.08 \\
\midrule
E8P (QUIP\#) & 2.5 & 8  & 41.20 & 57.58 & 28.75 & 51.10 & 57.46 & 20.61 & 93.63 & 50.05 \\
CLVQ (HIGGS) & 2.5 & 4  & 45.64 & 61.36 & 28.75 & 52.72 & 59.21 & 23.67 & 93.83 & 52.17 \\
% Lloyd-Max & 2.5 & 4  & 48.58 & 70.45 & 34.38 & 63.58 & 63.08 & 32.84 & 94.44 &  58.19 \\
Lloyd-Max & 2.5 & 8  & 48.48 & 67.93 & 34.58 & \textbf{65.05} & 63.12 & \textbf{30.87} & 94.91 & 57.85 \\
% \midrule
PRQ (Ours) & 2.5 & 8 & \textbf{50.16} & \textbf{69.70} & \textbf{33.54} & 63.80 & \textbf{63.42} & 30.37 & \textbf{95.46} & \textbf{58.06} \\
\midrule
E8 & 1.5 & 8  & 25.94 & 26.52 & 0.21 & 0.00 & 22.79 & 49.31 & 84.98 & 29.96 \\
% Lloyd-Max & 1.5 & 4 & 33.87  & 43.94 & 11.67  &  & 53.08 & 15.09 & 93.27 &  \\
% Lloyd-Max & 1.5 & 8  & 31.91 & 38.13 & 4.38 & 22.39 & 45.33 & 11.44 & 91.22 & 34.97 \\
Lloyd-Max & 1.5 & 16 & \textbf{33.84} & 40.91 & 4.38 & 22.98 & 48.92 & \textbf{11.74} & 91.96 & 36.39 \\
% Binary & 1.5 & 1  & 26.09 & 25.51 & 0.21 & 22.03 & 19.21 &  & 85.93 &  \\
% \midrule
PRQ (Ours) & 1.5 & 16 & 33.43 & \textbf{44.70} & \textbf{9.17} & \textbf{32.82} & \textbf{50.12} & 11.44 & \textbf{92.70} & \textbf{39.20} \\
\bottomrule
\end{tabular}
\label{tab:nano-ptq-weights-bs16}
\end{table}

\begin{table}[H]
\centering
\caption{Weight post-training quantization results on Nemotron-3 Super 120B-A12B. Block Size 16 }
\setlength{\tabcolsep}{3pt}
\renewcommand{\arraystretch}{1.1}

\begin{tabular}{l c c S S S S S S S S}
\toprule
 & & & \multicolumn{8}{c}{Accuracy (\%)} \\
\cmidrule(lr){4-11}
Method & Bits & Dim & {MMLU} & {GPQA} & {AIME} & {LiveCode} & {IF} & {SciCode} & {Ruler} & {Average} \\
\midrule

Baseline  & 16  & - & 80.78 & 80.30 & 91.88 & 74.08 & 61.71 & 41.52 & 96.62 & 75.27 \\
\midrule
NVFP4     & 4.5 & 1 & 80.52 & 79.80 & 92.08 & 75.40 & 62.71 & 42.50 & 96.88 & 75.70 \\
CLVQ (HIGGS) & 3.5 & 2.5  & 80.64 & 78.28 & 90.83 & 71.51 & 63.62 & 39.84 & 96.75 & 74.50 \\
PRQ (Ours) & 3.5 & 4  & 79.99 & 80.56 & 90.83 & 75.70 & 61.75 & 40.43 & 96.61 & 75.12 \\
\midrule
E8P (QUIP\#) & 2.5 & 8  & 75.52 & 61.62 & 70.42 & 59.62 & 59.38 & 32.25 & 95.45 & 64.89 \\
CLVQ (HIGGS) & 2.5 & 4  & 77.05 & 66.16 & 71.67 & 60.87 & 58.25 & 33.83 & 95.37 & 66.17 \\
Lloyd-Max & 2.5 & 4 & 79.42 & 76.52 & 89.79 & \textbf{71.73} & 61.21 &	40.43 &	96.39 & 73.64 \\
Lloyd-Max & 2.5 & 8  & \textbf{79.60} & \textbf{77.27} & \textbf{90.00} & 71.59 & 62.33 & 40.14 & \textbf{96.45} & \textbf{73.91} \\
PRQ (Ours) & 2.5 & 8 & 78.25 & 77.02 & 88.96 & 68.50 & \textbf{64.21} & \textbf{40.73} & 96.12 & 73.40 \\
\midrule
E8 & 1.5 & 8  & 30.91 & 25.25 & 0.00 & \multicolumn{1}{c}{$-$} & 14.75 & \multicolumn{1}{c}{$-$} & 90.08 & \multicolumn{1}{c}{$-$} \\
Lloyd-Max & 1.5 & 4  & 65.95 & 56.31 & 36.04 &	\multicolumn{1}{c}{$-$} & 54.54 &	24.36 &	94.35 &  \multicolumn{1}{c}{$-$}\\
Lloyd-Max & 1.5 & 8  & 59.97 & 40.40 & 11.25 & \multicolumn{1}{c}{$-$} & 49.96 & & 93.48 &  \\
Lloyd-Max & 1.5 & 16 & 63.74 & 42.42 & 17.29 & 29.96 & 50.62 & 18.84 & 93.52 & 45.20 \\
Binary & 1.5 & 1 & 35.18 & 27.02 & 0.00 & \multicolumn{1}{c}{$-$} & 23.21 & \multicolumn{1}{c}{$-$} & 90.18 &  \\
PRQ (Ours) & 1.5 & 16 & 65.67 & 53.28 & 32.71 & 46.62 & 54.46 & 25.94 & 94.27 & 53.28 \\
\bottomrule
\end{tabular}

\label{tab:super-bs16-weights-ptq}
\end{table}

\begin{table}[H]
\centering
\caption{Weight PTQ results on DeepSeek-R1 with microblock scaling (block size 16). Entries marked as $t_{\text{out}}$ indicate runs that timed out due to severe accuracy degradation.}
\setlength{\tabcolsep}{3.5pt}
\renewcommand{\arraystretch}{1}

\begin{tabular}{l c c S S S S S S}
\toprule
 & & & \multicolumn{6}{c}{Accuracy (\%)} \\
\cmidrule(lr){4-9}
Method & Bits & Dim & {MMLU $\uparrow$} & {GPQA $\uparrow$} & {AIME $\uparrow$} & {LiveCode $\uparrow$} & {SciCode $\uparrow$} & {Average $\uparrow$} \\
\midrule
Baseline  & 16 & - & 86.98 & 71.21 & 64.79 & 60.21 & 41.86 & 65.01 \\
\midrule
NVFP4 & 4.5 & 1 & 86.95 & 71.21 & 64.70 & 60.21 & 41.86 & 64.99 \\
CLVQ (HIGGS) & 3.5 & 2  & 86.90 & 71.21 & 63.54 & 59.40 & 38.76 & 63.96 \\
PRQ (Ours) & 3.5 & 4  & \textbf{86.98} & 70.83 & \textbf{64.79} & \textbf{59.99} & \textbf{40.24} & \textbf{64.57} \\
\midrule
E8P (QUIP\#) & 2.5 & 8  & 83.54 & 64.46 & 46.67 & 46.40 & 34.22 & 55.06 \\
CLVQ (HIGGS) & 2.5 & 4  & 84.05 & 65.40 & 48.54 & 47.21 & 32.74 & 55.59 \\
% Lloyd-Max & 2.5 & 8  & 86.59 & 69.76 & 63.12 & 57.56 & 39.64 & 63.33 \\
PRQ (Ours) & 2.5 & 8 & \textbf{86.53} & \textbf{69.13} & \textbf{61.46} & \textbf{58.88} & \textbf{38.06} & \textbf{62.81} \\
\midrule
Binary & 1.5 & 1  & 43.32 & \multicolumn{1}{c}{$t_{\mathrm{out}}$} &
\multicolumn{1}{c}{$t_{\mathrm{out}}$} &
0.00 &
\multicolumn{1}{c}{$t_{\mathrm{out}}$} &
\multicolumn{1}{c}{$-$} \\
E8 & 1.5 & 8  & 35.53 & \multicolumn{1}{c}{$t_{\mathrm{out}}$} &
\multicolumn{1}{c}{$t_{\mathrm{out}}$} &
\multicolumn{1}{c}{$t_{\mathrm{out}}$} &
\multicolumn{1}{c}{$t_{\mathrm{out}}$} &
\multicolumn{1}{c}{$-$} \\
Lloyd-Max & 1.5 & 16 & 75.83 & 50.57 & 16.88 & 24.82 & 17.36 & 37.09 \\
PRQ (Ours) & 1.5 & 16 & \textbf{79.18} & \textbf{55.43} & \textbf{31.25} & \textbf{34.88} & \textbf{23.96} & \textbf{44.94} \\
\bottomrule
\end{tabular}
\label{tab:deepseek-ptq-weights-bs16}
\end{table}

% \clearpage
\paragraph{Results with FP4 microscaling} Tables ~\ref{tab:nano-ptq-weights-bs16}, ~\ref{tab:super-bs16-weights-ptq}, and ~\ref{tab:deepseek-ptq-weights-bs16} report PTQ results on Nemotron-3 Nano \cite{blakeman2025nemotronnano}, Nemotron-3 Super \cite{nvidia2026nemotron3superopen} and DeepSeek-R1 \cite{deepseekai2025deepseekr1} respectively with microscaling (block size 16).

\subsection{QAD setup and results on Nemotron models}

Further we extended QAD on a larger Nemotron-3 Super model 120B MoE with 12B active parameters ~\cite{nvidia2026nemotron3superopen}. A detailed table \ref{tab:qad-nano} and \ref{tab:qad-super} comparing PRQ against prior codebooks, including the Gaussian-grid codebooks used in HIGGS \cite{alistarh2024linearityquant}, the E8/E8P lattice-based codebooks from QUIP \cite{tseng2024quip}, and binary codebooks at 1 bit is shown for Nemotron Nano and Nemotron Super models.

QAD requires significantly less data than the original model training. The exact amount of tokens depend on the model size and task complexity. For Nemotron-3 Nano model we required 10--20B tokens for the model to convergence where as for Nemotron-3 Super we were able to reach convergence within 3B tokens. 

Ablations were performed  over learning rate(lr) and loss functions. We studied 4 different learning rate obtained from last stage of post-training and found that lr 5e-6 with cosine decay reaching minimum lr of 5e-7 gave the best accuracy recovery. We also studied 4 loss functions - KL divergence, Hidden-cosine, Jensen-Shannon Divergence ~\cite{egiazarian2026bridginggappromiseperformance} and Jaccard loss and found out that Jaccard loss gave the best accuracy recovery even in the most aggressive case of 1 bit. To have a consistent recipe for all formats, we kept the same learning rate schedule and loss function across all formats. 

GPU requirements per-format for each model is as follows: Nemotron Nano was finetuned on 5,120 Nvidia H100 GPU-hrs and Nemotron Super required 24,500 H100 GPU-hrs.

\begin{table}[H]
\centering
\caption{Weight Quantization-Aware Distillation results on Nemotron-3 Nano}
\label{tab:qad-nano}
\setlength{\tabcolsep}{3pt}
\renewcommand{\arraystretch}{1.05}
\begin{tabular}{lcc cccccccc}
\toprule
& & & \multicolumn{8}{c}{Accuracy (\%) Higher is better} \\
\cmidrule(lr){4-11}
Method & Bits & Dim & MMLU & GPQA & AIME & LiveCode & IF & SciCode & Ruler & Average \\
\midrule
Baseline       & 16  & --  & 54.02 & 74.40 & 35.21 & 67.84 & 65.20 & 31.85 & 95.45 & 60.57 \\
\midrule
NVFP4          & 4.5 & 1   & 54.25 & 71.91 & 33.95 & 66.88 & 62.50 & 31.75 & 94.95 & 59.46 \\
\midrule
CLVQ (HIGGS)   & 3   & 2   & 52.98 & 73.43 & 35.00 & 67.76 & 64.00 & 33.33 & 94.67 & 60.17 \\
PRQ (Ours)     & 3   & 4   & 53.98 & 74.54 & 35.41 & 66.96 & 62.96 & 29.68 & 94.30 & 59.69 \\
\midrule
E8P (QUIP\#)   & 2   & 8   & 52.60 & 71.72 & 33.33 & 67.69 & 63.54 & 31.95 & 94.64 & 59.35 \\
CLVQ (HIGGS)   & 2   & 4   & 54.65 & 70.51 & 33.13 & 64.32 & 62.40 & 30.67 & 94.56 & 58.61 \\
PRQ (Ours)     & 2   & 8   & 52.54 & 70.20 & 33.33 & 65.79 & 62.36 & 30.28 & 94.82 & 58.47 \\
\midrule
E8             & 1   & 8   & 51.09 & 58.28    & 30.42 & 56.68 & 54.17 & 22.09   & 93.48 & 52.32    \\
Binary         & 1   & 1   & 36.31 & 21.92 & 0.20  & 1.83    & 18.47    & 0   & 74.09 & 21.83    \\
PRQ (Ours)     & 1   & 16  & 51.22 & 61.62 & 31.87 & 58.81 & 58.76  & 25.64    & 94.20 & 54.58    \\
\bottomrule
\end{tabular}
\end{table}

\begin{table}[H]
\centering
\caption{Weight Quantization-Aware Distillation results on Nemotron-3 Super. Entries marked "--" either timed out or didn't successfully run.}
\label{tab:qad-super}
\setlength{\tabcolsep}{3pt}
\renewcommand{\arraystretch}{1.05}
\begin{tabular}{lcc cccccccc}
\toprule
& & & \multicolumn{8}{c}{Accuracy (\%) Higher is better} \\
\cmidrule(lr){4-11}
Method & Bits & Dim & MMLU & GPQA & AIME & LiveCode & IF & SciCode & Ruler & Average \\
\midrule
Baseline       & 16  & --  & 80.84 & 79.80 & 91.46 & 75.99 & 62.58 & 40.53 & 96.81 & 75.43 \\
\midrule
NVFP4          & 4.5 & 1   & 80.43 & 79.60 & 92.29 & 74.89 & 62.83 & 40.34 & 96.68 & 75.29 \\
\midrule
CLVQ (HIGGS)   & 3   & 2   & 78.39 & 79.29 & 90.21 & 74.89 & 62.80 & 41.32 & 96.83 &  74.81 \\
\midrule
E8P (QUIP\#)   & 2   & 8   & 79.66 & -- & 90.63 & -- & 61.63 & 41.32 & 96.94 & -- \\
CLVQ (HIGGS)   & 2   & 4   & 73.1 & -- & 68.54 & -- & -- & 32.94 &  95.50 & -- \\
PRQ (Ours)     & 2   & 8   & 80.08 & 77.98 & 91.04 & 73.35 & 60.83 & 41.12 & 96.71 & 74.44 \\
\midrule
E8             & 1   & 8   & 65.79 & --    &  50.83 & 64.61 & --  &  40.53  & 95.40 & --    \\
Binary         & 1   & 1  & 58.94 & -- & 10.83 & --  & --    & --    & 82.41   & --    \\
PRQ (Ours)     & 1   & 16  & 77.02 & 73.73 & 82.50 & 68.36    & 58.62    & 35.99 & 96.65  & 70.41\\
\bottomrule
\end{tabular}
\end{table}

\clearpage
% Appendix: raw DGX Spark performance numbers. Generated by perf_appendix.py; do not edit by hand.
% Needs booktabs.

\section{Raw Performance Measurements on DGX Spark}
\label{app:perf-raw}

This appendix lists the measurements summarized in Section~\ref{sec:kernels}.

\subsection{Kernel Benchmark}
\label{app:kernel-raw}

\paragraph{Workloads.} Each model contributes the two projections of one MLP
(Table~\ref{tab:kernel-shapes}). $T$ is the number of input tokens of one GEMM call. PRQ1, PRQ2
and PRQ3 use one signed scale per 128 weights. A4 kernels take FP4 activations with one scale per
16 elements and are compared with the CUTLASS NVFP4 kernel; A16 kernels take BF16 activations and
are compared with BF16 \texttt{torch.mm}.

\paragraph{Measurement.} Each kernel is captured in a CUDA graph and timed with CUDA events,
with the L2 cache flushed before every timed replay. A reported latency is the median of the
trial medians (two warm-ups, three trials, three samples per trial). Tile shapes were tuned on
the Nemotron~3.5 Super and Lightning projections; the other shapes were swept over the winning
configurations for the same token count and variant, and the winners were timed again for
reporting. Given the sample count, gaps of a few percent around parity are within measurement
noise. Latencies cover the GEMM only and exclude activation quantization, packing,
nonlinearities and routing.

\begin{table}[h]
\centering
\small
\caption{Projections timed in the kernel benchmark, as output width $\times$ reduction width.}
\label{tab:kernel-shapes}
\begin{tabular}{llcc}
\toprule
Model & First projection & First & Down \\
\midrule
Nemotron 3.5 Super & up & $5376\times4096$ & $4096\times5376$ \\
Nemotron 3.5 Lightning & up & $3712\times2688$ & $2688\times3712$ \\
Gemma 4 26B & gate+up & $4224\times2816$ & $2816\times2112$ \\
Qwen 3.8 Flash-Next & gate+up & $1280\times2560$ & $2560\times640$ \\
DeepSeek V4 Flash & gate+up & $4096\times4096$ & $4096\times2048$ \\
\bottomrule
\end{tabular}
\end{table}

\begin{table}[h]
\centering
\small
\setlength{\tabcolsep}{4.5pt}
\caption{Combined latency of the two projections for the NVFP4 and BF16 baselines ($\mu$s) and speedup of each PRQ kernel: NVFP4 latency divided by the A4 kernel's, BF16 latency divided by the A16 kernel's. Values below one mean PRQ is slower. Table~\ref{tab:kernel-spark} reports the range of each column over the five models.}
\label{tab:kernel-speedup-full}
\begin{tabular}{lr rr ccc ccc}
\toprule
 & & \multicolumn{2}{c}{Baseline ($\mu$s)} & \multicolumn{3}{c}{Speedup over NVFP4 (A4)} & \multicolumn{3}{c}{Speedup over BF16 (A16)} \\
\cmidrule(lr){3-4}\cmidrule(lr){5-7}\cmidrule(lr){8-10}
Model & $T$ & NVFP4 & BF16 & PRQ1 & PRQ2 & PRQ3 & PRQ1 & PRQ2 & PRQ3 \\
\midrule
Nemotron 3.5 Super & 1 & 175.5 & 476.9 & 3.71 & 2.33 & 1.68 & 9.66 & 6.38 & 4.54 \\
 & 8 & 176.0 & 498.1 & 3.63 & 2.35 & 1.68 & 10.19 & 6.58 & 4.78 \\
 & 32 & 177.6 & 520.9 & 3.65 & 2.33 & 1.67 & 8.22 & 6.44 & 4.71 \\
 & 128 & 183.5 & 537.0 & 2.81 & 2.10 & 1.51 & 3.13 & 3.02 & 2.77 \\
 & 512 & 246.5 & 730.0 & 1.42 & 1.36 & 1.20 & 1.30 & 1.32 & 1.28 \\
 & 4096 & 1277.3 & 4333.5 & 1.17 & 1.13 & 1.00 & 1.09 & 1.08 & 1.06 \\
\midrule
Nemotron 3.5 Lightning & 1 & 84.4 & 270.3 & 2.74 & 1.90 & 1.47 & 8.32 & 6.08 & 4.52 \\
 & 8 & 84.6 & 269.9 & 2.63 & 1.90 & 1.49 & 8.24 & 5.99 & 4.73 \\
 & 32 & 84.8 & 282.0 & 2.61 & 1.90 & 1.49 & 6.00 & 5.54 & 4.47 \\
 & 128 & 90.6 & 295.7 & 1.86 & 1.65 & 1.27 & 3.23 & 3.15 & 2.84 \\
 & 512 & 133.8 & 389.3 & 1.34 & 1.23 & 1.13 & 1.39 & 1.42 & 1.34 \\
 & 4096 & 651.1 & 2044.3 & 1.20 & 1.16 & 1.00 & 1.07 & 0.92 & 1.05 \\
\midrule
Gemma 4 26B & 1 & 95.3 & 254.7 & 2.87 & 2.06 & 1.58 & 6.88 & 5.22 & 4.31 \\
 & 8 & 78.8 & 241.1 & 2.77 & 1.95 & 1.50 & 7.42 & 5.62 & 4.40 \\
 & 32 & 93.0 & 273.9 & 2.77 & 1.87 & 1.54 & 5.49 & 4.89 & 4.07 \\
 & 128 & 86.2 & 273.9 & 1.92 & 1.64 & 1.36 & 2.96 & 2.97 & 2.98 \\
 & 512 & 121.5 & 339.6 & 1.42 & 1.31 & 1.17 & 1.33 & 1.36 & 1.34 \\
 & 4096 & 690.6 & 2069.4 & 1.25 & 1.01 & 1.04 & 1.10 & 0.96 & 0.97 \\
\midrule
Qwen 3.8 Flash-Next & 1 & 43.0 & 84.3 & 2.16 & 1.63 & 1.57 & 3.74 & 3.24 & 2.63 \\
 & 8 & 36.9 & 71.9 & 2.06 & 1.80 & 1.39 & 3.51 & 2.93 & 2.50 \\
 & 32 & 43.5 & 79.7 & 2.17 & 1.75 & 1.52 & 2.64 & 2.40 & 2.20 \\
 & 128 & 37.6 & 85.4 & 1.24 & 1.16 & 0.93 & 2.50 & 2.36 & 2.12 \\
 & 512 & 52.2 & 117.5 & 1.22 & 1.19 & 1.16 & 1.34 & 1.30 & 1.28 \\
 & 4096 & 314.4 & 778.0 & 1.08 & 1.20 & 1.21 & 1.34 & 1.38 & 1.18 \\
\midrule
DeepSeek V4 Flash & 1 & 113.2 & 338.7 & 3.12 & 2.12 & 1.62 & 8.84 & 6.31 & 4.68 \\
 & 8 & 109.3 & 349.2 & 2.88 & 1.95 & 1.61 & 8.91 & 6.23 & 4.65 \\
 & 32 & 100.7 & 332.6 & 2.63 & 1.98 & 1.50 & 7.15 & 5.83 & 4.75 \\
 & 128 & 106.4 & 355.0 & 2.17 & 1.72 & 1.35 & 3.23 & 3.10 & 2.80 \\
 & 512 & 170.5 & 566.6 & 1.47 & 1.31 & 1.22 & 1.60 & 1.47 & 1.60 \\
 & 4096 & 802.6 & 2570.2 & 1.22 & 1.18 & 1.06 & 1.11 & 1.11 & 1.08 \\
\bottomrule
\end{tabular}
\end{table}

\begin{table}[p]
\centering
\small
\setlength{\tabcolsep}{4.5pt}
\caption{Latency of each projection in $\mu$s (Nemotron 3.5 Super, Nemotron 3.5 Lightning, Gemma 4 26B). \emph{first} is the up or fused gate+up projection of Table~\ref{tab:kernel-shapes}.}
\label{tab:kernel-latency-a}
\begin{tabular}{llr rr rrr rrr}
\toprule
 & & & \multicolumn{2}{c}{Baseline} & \multicolumn{3}{c}{FP4 activations (A4)} & \multicolumn{3}{c}{BF16 activations (A16)} \\
\cmidrule(lr){4-5}\cmidrule(lr){6-8}\cmidrule(lr){9-11}
Model & Proj. & $T$ & NVFP4 & BF16 & PRQ1 & PRQ2 & PRQ3 & PRQ1 & PRQ2 & PRQ3 \\
\midrule
Nemotron 3.5 Super & first & 1 & 87.8 & 273.4 & 24.6 & 37.6 & 52.3 & 24.6 & 37.8 & 53.0 \\
 &  & 8 & 87.3 & 248.5 & 24.3 & 36.6 & 51.9 & 24.3 & 38.6 & 52.2 \\
 &  & 32 & 88.8 & 258.1 & 24.3 & 37.6 & 53.0 & 28.9 & 39.9 & 55.3 \\
 &  & 128 & 90.8 & 265.9 & 30.4 & 42.8 & 61.1 & 79.6 & 81.6 & 91.9 \\
 &  & 512 & 120.5 & 374.5 & 87.7 & 91.9 & 102.2 & 262.5 & 270.0 & 278.6 \\
 &  & 4096 & 628.4 & 2137.8 & 539.4 & 554.7 & 621.6 & 1942.2 & 1948.4 & 2007.8 \\
\addlinespace[2pt]
 & down & 1 & 87.7 & 203.5 & 22.7 & 37.9 & 52.2 & 24.8 & 36.9 & 51.9 \\
 &  & 8 & 88.8 & 249.5 & 24.3 & 38.5 & 52.9 & 24.6 & 37.0 & 51.9 \\
 &  & 32 & 88.8 & 262.9 & 24.3 & 38.6 & 53.2 & 34.5 & 40.9 & 55.3 \\
 &  & 128 & 92.7 & 271.0 & 34.8 & 44.7 & 60.4 & 92.2 & 96.0 & 102.1 \\
 &  & 512 & 126.0 & 355.6 & 85.8 & 89.9 & 102.4 & 299.0 & 284.7 & 290.8 \\
 &  & 4096 & 648.9 & 2195.7 & 550.6 & 577.3 & 660.7 & 2042.2 & 2047.9 & 2072.7 \\
\midrule
Nemotron 3.5 Lightning & first & 1 & 41.7 & 133.3 & 14.7 & 22.2 & 28.7 & 16.4 & 22.2 & 29.4 \\
 &  & 8 & 42.7 & 135.9 & 16.1 & 22.2 & 28.5 & 16.4 & 22.5 & 28.7 \\
 &  & 32 & 41.7 & 142.3 & 16.1 & 22.4 & 28.7 & 22.2 & 24.3 & 31.4 \\
 &  & 128 & 45.8 & 148.2 & 22.2 & 26.3 & 34.4 & 50.9 & 51.2 & 57.2 \\
 &  & 512 & 71.7 & 208.4 & 53.1 & 60.1 & 63.2 & 136.9 & 138.2 & 147.2 \\
 &  & 4096 & 333.5 & 1037.0 & 272.5 & 284.8 & 314.4 & 934.9 & 1038.4 & 974.5 \\
\addlinespace[2pt]
 & down & 1 & 42.7 & 137.0 & 16.1 & 22.3 & 28.6 & 16.1 & 22.2 & 30.4 \\
 &  & 8 & 41.9 & 133.9 & 16.1 & 22.2 & 28.4 & 16.4 & 22.6 & 28.4 \\
 &  & 32 & 43.1 & 139.7 & 16.4 & 22.2 & 28.4 & 24.8 & 26.6 & 31.7 \\
 &  & 128 & 44.8 & 147.5 & 26.4 & 28.4 & 36.7 & 40.7 & 42.7 & 47.0 \\
 &  & 512 & 62.1 & 180.9 & 46.7 & 48.8 & 55.0 & 143.0 & 136.8 & 143.0 \\
 &  & 4096 & 317.6 & 1007.3 & 268.3 & 276.6 & 334.9 & 973.5 & 1175.6 & 972.9 \\
\midrule
Gemma 4 26B & first & 1 & 61.7 & 167.6 & 21.1 & 29.9 & 39.9 & 21.2 & 30.4 & 36.8 \\
 &  & 8 & 47.4 & 156.4 & 16.2 & 24.3 & 31.5 & 18.1 & 24.7 & 32.5 \\
 &  & 32 & 59.4 & 187.1 & 21.2 & 31.5 & 37.2 & 25.6 & 33.5 & 42.0 \\
 &  & 128 & 50.7 & 175.9 & 24.6 & 30.5 & 36.9 & 51.9 & 55.3 & 59.4 \\
 &  & 512 & 73.6 & 213.7 & 53.0 & 56.0 & 63.1 & 159.4 & 155.3 & 159.8 \\
 &  & 4096 & 380.2 & 1196.3 & 318.3 & 324.3 & 367.3 & 1060.6 & 1272.5 & 1255.7 \\
\addlinespace[2pt]
 & down & 1 & 33.5 & 87.1 & 12.1 & 16.4 & 20.5 & 15.8 & 18.4 & 22.3 \\
 &  & 8 & 31.4 & 84.7 & 12.3 & 16.1 & 20.9 & 14.3 & 18.1 & 22.3 \\
 &  & 32 & 33.6 & 86.8 & 12.3 & 18.1 & 23.3 & 24.3 & 22.5 & 25.3 \\
 &  & 128 & 35.5 & 98.0 & 20.2 & 22.2 & 26.4 & 40.6 & 36.8 & 32.5 \\
 &  & 512 & 47.8 & 126.0 & 32.8 & 36.5 & 40.7 & 96.3 & 93.9 & 94.2 \\
 &  & 4096 & 310.4 & 873.1 & 234.5 & 356.1 & 294.1 & 816.9 & 881.4 & 869.5 \\
\bottomrule
\end{tabular}
\end{table}

\begin{table}[p]
\centering
\small
\setlength{\tabcolsep}{4.5pt}
\caption{Latency of each projection in $\mu$s (Qwen 3.8 Flash-Next, DeepSeek V4 Flash).}
\label{tab:kernel-latency-b}
\begin{tabular}{llr rr rrr rrr}
\toprule
 & & & \multicolumn{2}{c}{Baseline} & \multicolumn{3}{c}{FP4 activations (A4)} & \multicolumn{3}{c}{BF16 activations (A16)} \\
\cmidrule(lr){4-5}\cmidrule(lr){6-8}\cmidrule(lr){9-11}
Model & Proj. & $T$ & NVFP4 & BF16 & PRQ1 & PRQ2 & PRQ3 & PRQ1 & PRQ2 & PRQ3 \\
\midrule
Qwen 3.8 Flash-Next & first & 1 & 29.6 & 57.1 & 12.0 & 18.2 & 17.5 & 14.5 & 16.1 & 20.2 \\
 &  & 8 & 22.5 & 45.3 & 9.9 & 12.3 & 16.4 & 12.3 & 14.3 & 18.4 \\
 &  & 32 & 22.5 & 48.3 & 10.3 & 12.9 & 16.2 & 18.2 & 18.8 & 22.2 \\
 &  & 128 & 22.5 & 53.0 & 18.4 & 20.3 & 26.3 & 20.2 & 22.1 & 24.2 \\
 &  & 512 & 27.7 & 74.6 & 22.5 & 22.5 & 24.5 & 55.0 & 55.3 & 57.1 \\
 &  & 4096 & 181.6 & 532.2 & 175.0 & 144.1 & 141.1 & 393.9 & 379.6 & 473.4 \\
\addlinespace[2pt]
 & down & 1 & 13.4 & 27.2 & 7.9 & 8.2 & 9.9 & 8.0 & 9.9 & 11.9 \\
 &  & 8 & 14.3 & 26.6 & 8.0 & 8.2 & 10.2 & 8.2 & 10.2 & 10.3 \\
 &  & 32 & 21.0 & 31.4 & 9.8 & 12.0 & 12.4 & 12.0 & 14.5 & 14.1 \\
 &  & 128 & 15.0 & 32.4 & 12.0 & 12.2 & 14.0 & 14.0 & 14.0 & 16.1 \\
 &  & 512 & 24.5 & 43.0 & 20.2 & 21.2 & 20.7 & 32.8 & 34.8 & 34.8 \\
 &  & 4096 & 132.8 & 245.8 & 117.2 & 118.7 & 119.0 & 186.3 & 185.0 & 184.5 \\
\midrule
DeepSeek V4 Flash & first & 1 & 76.6 & 226.3 & 23.0 & 33.5 & 45.8 & 24.3 & 33.5 & 46.8 \\
 &  & 8 & 73.7 & 233.5 & 23.9 & 36.5 & 43.7 & 25.1 & 35.8 & 50.2 \\
 &  & 32 & 64.2 & 211.0 & 22.2 & 30.8 & 41.7 & 28.4 & 34.8 & 43.6 \\
 &  & 128 & 69.4 & 225.3 & 30.4 & 37.6 & 48.9 & 71.4 & 73.7 & 81.8 \\
 &  & 512 & 111.4 & 404.1 & 73.2 & 84.7 & 89.0 & 235.5 & 270.0 & 234.5 \\
 &  & 4096 & 494.3 & 1721.9 & 425.7 & 438.0 & 483.5 & 1527.5 & 1531.5 & 1578.7 \\
\addlinespace[2pt]
 & down & 1 & 36.6 & 112.4 & 13.2 & 19.8 & 24.3 & 14.1 & 20.2 & 25.5 \\
 &  & 8 & 35.5 & 115.7 & 14.1 & 19.5 & 24.3 & 14.1 & 20.2 & 24.9 \\
 &  & 32 & 36.5 & 121.6 & 16.0 & 20.2 & 25.2 & 18.1 & 22.2 & 26.3 \\
 &  & 128 & 37.0 & 129.7 & 18.6 & 24.2 & 29.8 & 38.6 & 40.7 & 44.8 \\
 &  & 512 & 59.1 & 162.5 & 42.7 & 45.0 & 50.9 & 119.0 & 116.1 & 118.9 \\
 &  & 4096 & 308.4 & 848.3 & 234.3 & 241.3 & 270.2 & 780.3 & 790.2 & 803.4 \\
\bottomrule
\end{tabular}
\end{table}

\subsection{End-to-End Measurements}
\label{app:e2e-raw}

Tables~\ref{tab:e2e-raw-isl} and~\ref{tab:e2e-raw-batch} give the absolute vLLM measurements behind
Figure~\ref{fig:e2e-spark}: time to first token (TTFT, seconds) and output tokens per second (TPS), with
4K output tokens in every run. Nemotron~3.5 Super does not fit in memory in BF16. A dash marks a
configuration that was not measured.

\begin{table}[h]
\centering
\small
\setlength{\tabcolsep}{4.5pt}
\caption{End-to-end results on DGX Spark for a single request, by input length (tokens). TTFT in seconds (lower is better), TPS in output tokens per second (higher is better).}
\label{tab:e2e-raw-isl}
\begin{tabular}{ll rrrr rrrr}
\toprule
 & & \multicolumn{4}{c}{TTFT (s)} & \multicolumn{4}{c}{TPS} \\
\cmidrule(lr){3-6}\cmidrule(lr){7-10}
Model & Format & 1K & 8K & 32K & 128K & 1K & 8K & 32K & 128K \\
\midrule
Qwen 3.8 27B & BF16 & 0.73 & 5.44 & 23.7 & 129.0 & 4.5 & 4.4 & 4.3 & 3.8 \\
 & NVFP4 & 0.39 & 3.26 & 15.4 & 96.2 & 7.9 & 7.7 & 7.4 & 6.2 \\
 & IQ2 & 0.92 & 5.72 & 25.0 & 133.0 & 9.3 & 9.1 & 8.6 & 7.0 \\
 & PRQ2 (ours) & 0.42 & 3.27 & 15.2 & 93.8 & 10.0 & 9.7 & 9.2 & 7.4 \\
 & PRQ1 (ours) & 0.41 & 3.27 & 15.1 & 94.1 & 10.9 & 10.6 & 10.0 & 7.8 \\
\midrule
Nemotron 3.5 Super & BF16 & \multicolumn{8}{c}{\emph{does not fit in memory}} \\
 & NVFP4 & 0.63 & 3.42 & 14.5 & 69.5 & 11.5 & 11.5 & 11.4 & 10.9 \\
 & IQ2 & 0.57 & 3.80 & 15.8 & 75.1 & 12.6 & 12.6 & 12.5 & 12.0 \\
 & PRQ2 (ours) & 0.46 & 2.95 & 12.6 & 61.5 & 12.4 & 12.4 & 12.5 & 12.0 \\
 & PRQ1 (ours) & 0.44 & 2.92 & 12.7 & 61.9 & 13.0 & 13.0 & 12.9 & 12.3 \\
\midrule
Gemma 4 26B & BF16 & 0.29 & 1.71 & 9.86 & 103.3 & 23.2 & 22.7 & 21.5 & 17.9 \\
 & NVFP4 & 0.16 & 1.28 & 8.07 & 79.5 & 29.1 & 28.6 & 27.1 & 22.1 \\
 & IQ2 & 0.18 & 1.52 & 9.04 & 83.7 & 30.9 & 30.4 & 28.3 & 22.8 \\
 & PRQ2 (ours) & 0.15 & 1.26 & 7.98 & 79.2 & 31.1 & 30.4 & 28.4 & 22.8 \\
 & PRQ1 (ours) & 0.14 & 1.25 & 8.00 & 79.1 & 31.5 & 30.9 & 29.2 & 23.4 \\
\bottomrule
\end{tabular}
\end{table}

\begin{table}[h]
\centering
\small
\setlength{\tabcolsep}{4.5pt}
\caption{End-to-end results on DGX Spark for concurrent requests, by batch size. TTFT in seconds (lower is better), TPS in output tokens per second (higher is better). $^\ast$: not measured; interpolated from the measurements at batch sizes 4 and 16 (TTFT linearly, TPS geometrically).}
\label{tab:e2e-raw-batch}
\begin{tabular}{ll rrr rrr}
\toprule
 & & \multicolumn{3}{c}{TTFT (s)} & \multicolumn{3}{c}{TPS} \\
\cmidrule(lr){3-5}\cmidrule(lr){6-8}
Model & Format & 2 & 4 & 8 & 2 & 4 & 8 \\
\midrule
Qwen 3.8 27B & BF16 & 35.4 & 60.9 & 110.0 & 4.0 & 3.6 & 3.0 \\
 & NVFP4 & 24.2 & 42.0 & 78.2 & 6.8 & 5.8 & 4.5 \\
 & IQ2 & 36.9 & 64.5 & 116.1 & 7.8 & 6.5 & 4.8 \\
 & PRQ2 (ours) & 23.3 & 40.4 & 73.7 & 8.4 & 7.0 & 5.2 \\
 & PRQ1 (ours) & 23.0 & 40.1 & 73.2 & 9.0 & 7.4 & 5.4 \\
\midrule
Nemotron 3.5 Super & BF16 & \multicolumn{6}{c}{\emph{does not fit in memory}} \\
 & NVFP4 & 19.1 & 33.0 & 60.0$^\ast$ & 10.4 & 7.8 & 7.2$^\ast$ \\
 & IQ2 & 23.9 & 42.2 & 75.0 & 11.4 & 9.4 & 6.9 \\
 & PRQ2 (ours) & 19.1 & 34.2 & 62.4 & 11.4 & 9.5 & 7.1 \\
 & PRQ1 (ours) & 19.0 & 34.2 & 62.3 & 12.1 & 10.3 & 7.9 \\
\midrule
Gemma 4 26B & BF16 & 14.8 & 24.9 & 44.5 & 18.7 & 13.2 & 9.2 \\
 & NVFP4 & 11.7 & 19.7 & 36.3 & 27.8 & 21.8 & 15.2 \\
 & IQ2 & 13.6 & 22.8 & 41.4 & 28.1 & 21.2 & 14.4 \\
 & PRQ2 (ours) & 12.2 & 20.7 & 37.3 & 28.4 & 21.4 & 14.8 \\
 & PRQ1 (ours) & 12.2 & 20.6 & 37.2 & 29.1 & 22.0 & 15.2 \\
\bottomrule
\end{tabular}
\end{table}